%% file: main.tex
\documentclass[10pt,twocolumn,letterpaper]{article}

\usepackage{cvpr}              %
\usepackage{standalone}

\input{preamble}

\definecolor{cvprblue}{rgb}{0.21,0.49,0.74}
\usepackage[pagebackref,breaklinks,colorlinks,allcolors=cvprblue]{hyperref}

\def\confName{CVPR}
\def\confYear{2027}

\title{UniGameBench: Unified Benchmark for Diverse Game Generation with Fine-Grained Vision-Grounded Verification}
\author{
Qixiang Yin\textsuperscript{1,5},
Huanjin Yao\textsuperscript{2},
Cai Yuchen\textsuperscript{3},
Defan Xue\textsuperscript{1},
Jianghao Chen\textsuperscript{5},
Ziyi Wang\textsuperscript{1},\\
Fei Su\textsuperscript{1,4},
Zhicheng Zhao\textsuperscript{1,4,*} \\
\textsuperscript{1} Beijing University of Posts and Telecommunications\quad
\textsuperscript{2} HKUST \quad \textsuperscript{3} USTC \\
\textsuperscript{4} Key Laboratory of Interactive Technology and Experience System, Ministry of Culture and Tourism \\
\textsuperscript{5} Zhongguancun Academy, Beijing, China  \quad \textsuperscript{*} Corresponding Author 
\\ \texttt{\{buptyqx,zhaozc\}@bupt.edu.cn} \\ }

\begin{document}
\maketitle
\begin{abstract}
Large language models can generate increasingly complex games, yet evaluating whether these games function correctly throughout gameplay remains challenging. Successful execution and convincing visuals alone do not establish that interacting mechanics, state transitions, and multi-stage objectives are implemented as specified. To this end, we introduce UniGameBench, a unified benchmark for game generation with skill-guided, vision-grounded functional verification. UniGameBench comprises 100 human-reviewed, requirement-rich tasks spanning 18 genres, seven implementation technologies, and 2D, 2.5D, and 3D presentation formats. Task requirements are mapped to 782 interaction trajectories containing 2,198 checkpoints across nine diagnostic capabilities. Execution skills guide adaptive interaction and recovery, while checkpoints specify the observable behaviors to verify. An execution subagent collects timestamped gameplay evidence, which a separate review subagent assesses against fixed checkpoint criteria. Experiments across eight models and two agent harnesses show that configurations with 99\% launch success can pass fewer than 60\% of checkpoints, exposing a substantial gap between launchability and verified functionality. Functional performance and generation efficiency vary substantially across model–harness configurations. An ablation on DeepSeek V4 Flash further shows that increasing reasoning effort improves pass rates across all nine capabilities. Case analysis reveals inconsistent rule enforcement, incomplete state restoration, and broken state-dependent feedback during multi-stage gameplay. UniGameBench links task requirements to interaction evidence, enabling fine-grained assessment of generated games throughout gameplay.
\end{abstract}

\input{src/intro}

\input{src/related_work}
\input{src/method}

\input{src/Evaluation}

{
    \small
    \bibliographystyle{ieeenat_fullname}
    \bibliography{main}
}

\input{appendix}

\end{document}

%% file: preamble.tex
\usepackage{tabularx}
\usepackage{colortbl}
\usepackage{pifont}
\definecolor{ugbsoft}{rgb}{0.94,0.97,0.98}
\providecommand{\yes}{\textcolor{cvprblue}{\ding{51}}}
\providecommand{\no}{\ding{55}}
\providecommand{\partly}{\ensuremath{\circ}}
\providecommand{\nr}{\textemdash}
\usepackage[table]{xcolor}
\usepackage{tabularx}
\usepackage{booktabs}
\usepackage{array}
\usepackage{tabularx}
\usepackage{booktabs}       %
\usepackage{tabularx}       %
\usepackage{multirow}       %
\usepackage[table]{xcolor}  %
\usepackage{array}          %
\definecolor{ugbsoft}{RGB}{235,243,252}
\usepackage{booktabs}
\usepackage{tabularx}
\usepackage{multirow}
\usepackage[table]{xcolor}
\usepackage{booktabs,tabularx,array,makecell}
\usepackage{xcolor,colortbl}

\providecolor{ugbsoft}{RGB}{235,243,252}
\usepackage{indentfirst}
\newcommand{\capbadge}[3]{%
  \begingroup
  \setlength{\fboxsep}{3pt}%
  \colorbox{#2}{%
    \textcolor{#3}{\ttfamily\bfseries #1}%
  }%
  \endgroup
}

\definecolor{cvprblue}{rgb}{0.21,0.49,0.74}
\usepackage[pagebackref,breaklinks,colorlinks,allcolors=cvprblue]{hyperref}
\usepackage[T1]{fontenc}
\usepackage{graphicx}
\usepackage{booktabs}
\usepackage{array,tabularx,longtable,colortbl}
\usepackage{amsmath,amssymb}
\usepackage{xcolor}
\usepackage{url}
\usepackage{tcolorbox}
\tcbuselibrary{breakable}
\usepackage{placeins}
\expandafter\def\expandafter\UrlBreaks\expandafter{\UrlBreaks\do\-\do\_}
\graphicspath{{judge_worked_examples/}}

\definecolor{ugbInventoryStripe}{HTML}{F2F5F7}
\definecolor{ugbReqKBg}{HTML}{E8F0F7}
\definecolor{ugbReqKFg}{HTML}{285B7C}
\definecolor{ugbReqUBg}{HTML}{F8EFE2}
\definecolor{ugbReqUFg}{HTML}{875D2E}
\newcommand{\ugbreqid}[2]{\begingroup\setlength{\fboxsep}{3pt}\colorbox{ugbReq#1Bg}{\textcolor{ugbReq#1Fg}{\sffamily\bfseries\strut #2}}\endgroup}
\definecolor{ugbDesignBg}{HTML}{E8F0F7}
\definecolor{ugbDesignFg}{HTML}{285B7C}
\definecolor{ugbRefineBg}{HTML}{F0EBF6}
\definecolor{ugbRefineFg}{HTML}{675087}
\definecolor{ugbReviewBg}{HTML}{F8EFE2}
\definecolor{ugbReviewFg}{HTML}{875D2E}
\definecolor{ugbSuperviseBg}{HTML}{E7F2EE}
\definecolor{ugbSuperviseFg}{HTML}{326B58}
\newenvironment{ugbprompt}[3]{%
\begin{tcolorbox}[breakable,title={#1},title after break={#1\enspace\textnormal{(continued)}},
colback=white,colframe=#2!55!white,colbacktitle=#3,coltitle=#2,
fonttitle=\normalfont\sffamily\bfseries\small,fontupper=\small,
boxrule=.45pt,arc=1.2mm,left=3mm,right=3mm,top=2.5mm,bottom=2.5mm,
before skip=10pt,after skip=12pt]
\setlength{\parskip}{5pt}\setlength{\parindent}{0pt}
}{\end{tcolorbox}}

\definecolor{ugbTaskSBg}{HTML}{E8F0F7}
\definecolor{ugbTaskSFg}{HTML}{285B7C}
\definecolor{ugbTaskCBg}{HTML}{E9F2E8}
\definecolor{ugbTaskCFg}{HTML}{3C6C40}
\definecolor{ugbTaskPBg}{HTML}{FAEEDC}
\definecolor{ugbTaskPFg}{HTML}{925D22}
\definecolor{ugbTaskGBg}{HTML}{F0E9F6}
\definecolor{ugbTaskGFg}{HTML}{6D4D8A}
\definecolor{ugbTaskNBg}{HTML}{E3F2F4}
\definecolor{ugbTaskNFg}{HTML}{286B76}
\definecolor{ugbTaskABg}{HTML}{F8E9EE}
\definecolor{ugbTaskAFg}{HTML}{964B65}
\definecolor{ugbTaskTBg}{HTML}{EDEAF7}
\definecolor{ugbTaskTFg}{HTML}{655087}
\definecolor{ugbTaskRBg}{HTML}{F7F0D8}
\definecolor{ugbTaskRFg}{HTML}{766126}
\definecolor{ugbTaskDBg}{HTML}{ECEFF1}
\definecolor{ugbTaskDFg}{HTML}{465561}
\newcommand{\ugbtaskcap}[1]{\begingroup\setlength{\fboxsep}{2.5pt}\colorbox{ugbTask#1Bg}{\textcolor{ugbTask#1Fg}{\sffamily\bfseries\strut #1}}\endgroup}
\usepackage{titletoc}

%% file: src/intro.tex
\section{Introduction}
\label{sec:introduction}

\begin{table*}[t]
\centering
\caption{\textbf{Comparison of game generation benchmarks and systems.}
The comparison highlights benchmark scale, task diversity,
evaluation methods, and fine-grained functional verification.
\yes~Supported;
\no~Not covered;
\partly~Partially supported;
\nr~Not established.}
\label{tab:prior-work}

\begingroup
\scriptsize
\setlength{\tabcolsep}{4pt}
\renewcommand{\arraystretch}{1.2}

\begin{tabularx}{\textwidth}{
@{}
l
c
l
c
c
c
c
>{\raggedright\arraybackslash}X
c
@{}
}
\toprule

\multicolumn{1}{c}{\multirow{2}{*}{\textbf{Work}}} &
\multirow{2}{*}{\textbf{Date}} &
\multicolumn{1}{c}{\multirow{2}{*}{\textbf{Engine}}} &
\multirow{2}{*}{\textbf{Size}} &
\multicolumn{3}{c}{\textbf{Task Coverage}} &
\multicolumn{2}{c}{\textbf{Verification}} \\

\cmidrule(lr){5-7}
\cmidrule(l){8-9}

& & & &
\textbf{Multi-Engine} &
\textbf{Multi-Dim.} &
\textbf{Multi-Harness} &
\multicolumn{1}{c}{\textbf{Evaluation}} &
\textbf{Fine-grained Checks} \\

\midrule

DreamGarden~\cite{earle2025dreamgarden}
& 2024-10 & Unreal & --
& \no & \no & \no
& User study & \no \\

UnrealLLM~\cite{tang2025unrealllm}
& 2025-07 & Unreal & --
& \no & \no & \no
& Technical \& visual metrics & \no \\

GameDevBench~\cite{chi2026gamedevbench}
& 2026-02 & Godot & 333
& \no & \yes & \yes
& Test scripts & \no \\

AutoUE~\cite{yin2026autoue}
& 2026-03 & Unreal & 20
& \no & \no & \no
& LLM judge \& playtesting & \partly \\

Mage~\cite{liu2026mage}
& 2026-05 & Unity & 26
& \no & \nr & \no
& Compile \& structural checks & \no \\

GameCraft-Bench~\cite{luo2026gamecraftbench}
& 2026-06 & Godot & 140
& \no & \no & \yes
& Trace replay + VLM judge & \partly \\

JAMER~\cite{sun2026jamer}
& 2026-06 & Godot & 300
& \no & \nr & \no
& Structural \& runtime checks & \no \\

GameEngineBench~\cite{la2026gameenginebench}
& 2026-07 & Unreal & 110
& \no & \nr & \yes
& Tests + LLM judge & \no \\

MAGIC~\cite{Fan2026MAGICTG}
& 2026-07 & Unity & 100
& \no & \no & \no
& Transition agent & \partly \\

GameXpert-Bench~\cite{chen2026gamexpertbench}
& 2026-08 & Browser & 214
& \nr & \yes & \yes
& Live tests + human review & \partly \\

GameASG-Bench~\cite{zhang2026gameasgbench}
& 2026-09 & Browser & 47
& \partly & \yes & \yes
& Static \& browser tests & \partly \\

GameLogicBench~\cite{che2026gamelogicbench}
& 2026-09 & Godot & 72
& \no & \nr & \yes
& Tick-level assertions & \partly \\

\midrule

\rowcolor{ugbsoft}
\textbf{UniGameBench}
& \textbf{Ours}
& \textbf{Multi-engine}
& \textbf{100}
& \yes & \yes & \yes
& \textbf{Skill-guided vision interaction}
& \yes \\

\bottomrule
\end{tabularx}

\endgroup
\end{table*}

Recent advances in large language models (LLMs)~\citep{team2026kimi,qwen3.8,xu2026deepseekv41,glm5team2026glm5vibecodingagentic,singh2025gpt5} have enabled the generation of increasingly complex games from natural-language specifications. However, evaluating the quality of a generated game remains a fundamental challenge. A game is more than executable code or a visually convincing scene; it is an interactive system composed of interconnected mechanics, dynamic states, and player-driven interactions~\citep{todd2024gavel,yang2024holodeck}. A generated racing game, for example, may render correctly and respond to basic controls, yet fail to recover from collisions, preserve progress, or recognize completion conditions. This motivates a central question: \emph{\textbf{how can we systematically assess whether diverse AI-generated games satisfy their specified behavioral requirements?}}

As summarized in Table~\ref{tab:prior-work}, existing game-generation benchmarks and systems assess generated artifacts through behavioral tests~\citep{chi2026gamedevbench,la2026gameenginebench}, replay-based scoring~\citep{luo2026gamecraftbench} and targeted transition testing~\citep{Fan2026MAGICTG}. In this paper, we focus on assessing individual behavioral requirements within the evolving context of gameplay. Earlier interactions may establish the conditions required by later checks, while a single interaction can expose multiple properties that need separate judgments. Our verification design couples skill-guided adaptive interaction and recovery with checkpoints that retain shared gameplay history and explicit, fixed criteria for individual assessments~\citep{bruce2024genie}. 

Such a framework must address two coupled requirements. First, its task suite must capture differences across genres, implementation technologies, and presentation dimensions, together with the interacting systems and delivery constraints encountered in game development~\citep{luo2026game_survey1,gallotta2024game_survey2}. Second, its evaluation protocol must connect behavioral requirements to the gameplay conditions under which they can be assessed. The behavior of a mechanic may depend on earlier actions, accumulated state, or progress toward a multi-stage objective. Verification must therefore exercise relevant action sequences through vision-guided interaction and collect visual evidence of the resulting game behavior and state transitions.

To this end, we introduce \textbf{UniGameBench}, a unified benchmark and verification framework comprising 100 tasks across 18 game genres and seven implementation technologies, with 2D, 2.5D, and 3D presentation. The task specifications combine creative goals with explicit gameplay and delivery requirements, covering visual appearance, interacting mechanics, progression, failure recovery, and runtime behavior. These requirements create generation tasks in which multiple functional components must operate coherently as gameplay progresses.

UniGameBench designs its checkpoints to preserve dependencies across gameplay stages while separating judgments for distinct behavioral properties. Each checkpoint specifies the test conditions, relevant interaction, and observable outcome required for a positive judgment. Checkpoints with sequential dependencies share a gameplay session, allowing earlier actions to establish the state and history needed for later checks. For example, a collision supports separate checks of physical response and visual feedback, while creating the conditions for subsequent recovery and resumed play. Compared with fixed-trace replay~\citep{luo2026gamecraftbench}, execution skills adapt interactions and recovery to the observed game state while keeping the implementation and checkpoint criteria unchanged. A separate review agent assesses timestamped evidence for the required conditions, actions, and outcomes without seeing the executor’s proposed judgments. Each checkpoint is assigned to one of nine diagnostic capabilities, supporting analysis of which behavioral properties fail within a shared gameplay trajectory. Our main contributions are summarized as follows:
\begin{enumerate}[leftmargin=1.4em,itemsep=4pt,topsep=3pt]
    \item \textbf{A unified benchmark for complex game generation.} We construct 100 diverse tasks spanning game genres, implementation technologies, and presentation dimensions, with interconnected mechanics and comprehensive delivery requirements.
    \item \textbf{A skill-guided interactive verification framework.} We combine requirement-aligned, long-horizon vision-guided gameplay interaction with structured checkpoints and independent visual evidence review to provide fine-grained, evidence-grounded assessment of game functionality.
    \item \textbf{A comprehensive evaluation across models and harnesses.} We conduct extensive experiments across diverse models and agent harnesses, with detailed analyses of their performance and failure modes in complex game generation.
\end{enumerate}

%% file: src/related_work.tex
\section{Related Work}

\begin{figure*}[ht]
  \centering
   \includegraphics[width=0.95\linewidth]{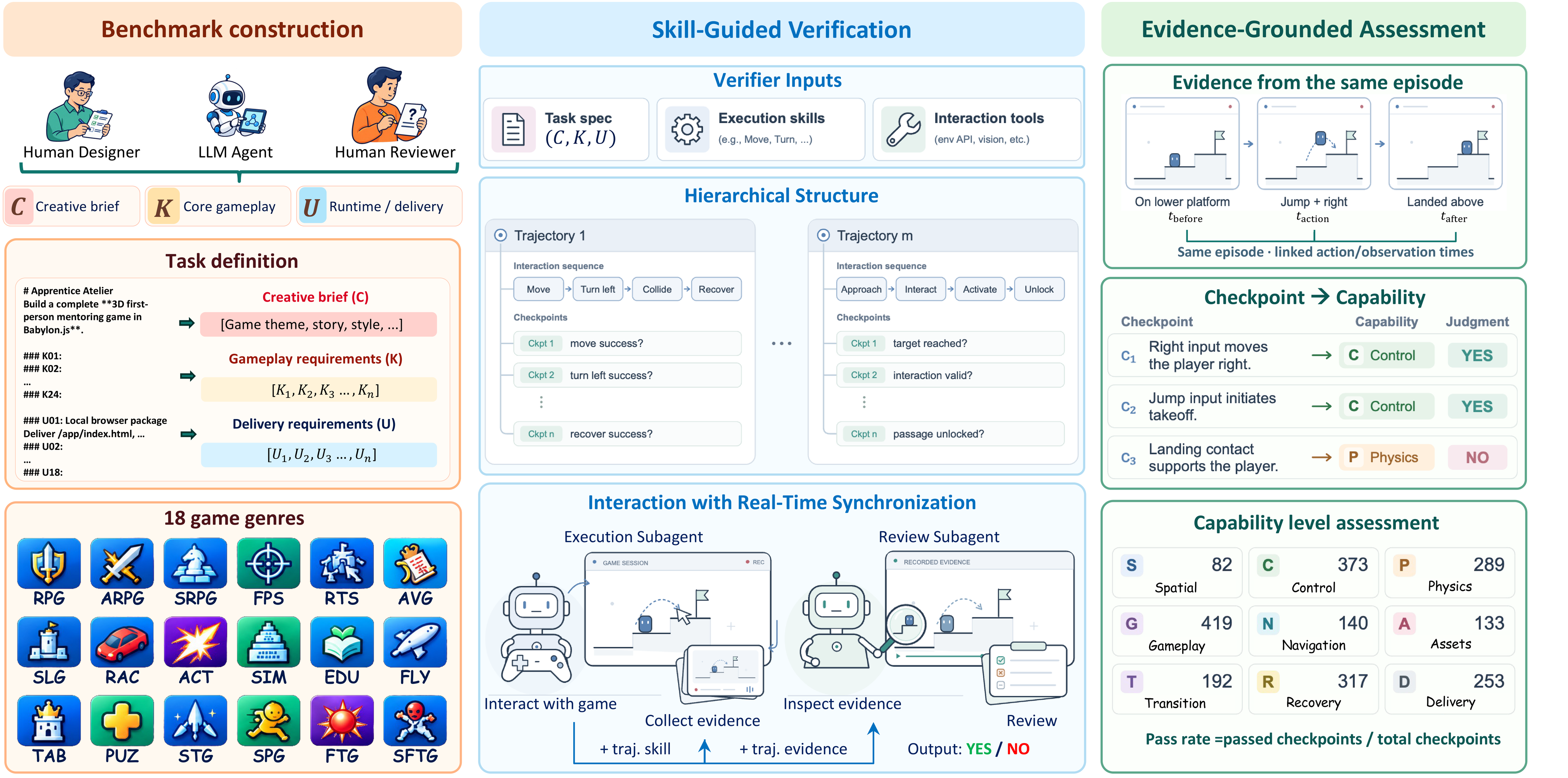}
\caption{\textbf{Overview of UniGameBench.} (Left, Sec~\ref{sec:contracts}) Human-LLM collaboration constructs tasks across 18 game genres. (Middle, Sec~\ref{sec:verification}) Skill-guided subagents execute trajectories and review interaction evidence. (Right, Sec~\ref{sec:judgment}) Binary judgments on 2,198 checkpoints yield overall and capability-level pass rates across nine diagnostic capabilities.}
   \label{fig:main}
\end{figure*}

\subsection{Coding Agents for Game Development}
Agentic game development requires coordinating code~\citep{sudhakaran2023mariogpt,hu2024game,yang2024swe_agent,wang2025openhands}, assets, and engine state to produce executable interactive systems~\citep{valevski2025diffusion}.
Recent work addresses this integration challenge through structured planning and engine-aware orchestration, organizing dependencies among development steps and aligning implementation with engine constraints~\citep{earle2025dreamgarden,tang2025unrealllm,yin2026autoue,la2026gameenginebench}.
Complementary approaches use reusable development skills, accumulated experience, and observed failures to guide implementation and repair~\citep{turkel2026opengameeval,chen2026swe_game,silvestrini2026gdks_game}.
Execution and player-facing feedback further support iterative refinement by revealing problems that emerge during gameplay~\citep{huang2026gui_play2code,wu2026code2games}.
Together, these research directions highlight two complementary requirements for reliable game development: coherent integration of interdependent components and sustained verification of their behavior during play~\citep{gca2026,yang2026gamego}.

\subsection{Benchmarks for Game Generation}
Existing benchmarks assess game-development capabilities at different levels, from implementing individual features to building complete games and maintaining functionality across revisions~\citep{chi2026gamedevbench,la2026gameenginebench,sun2026jamer,chen2026gamexpertbench}.
As evaluation expands to complete interactive systems, establishing correctness requires evidence of how implemented features behave together during play.
Gameplay-based assessment captures observable behavior across varied implementations~\citep{luo2026gamecraftbench,huang2026gui_play2code}, while executable contracts and state assertions provide explicit checks of specified rules and outcomes~\citep{zhang2026gameasgbench,che2026gamelogicbench}.
UniGameBench combines requirement-rich tasks with skill-guided, long-horizon gameplay and evidence-grounded checkpoints to support fine-grained functional assessment.

%% file: src/method.tex
\section{UniGameBench}
\label{sec:method}

\begin{figure*}[ht]
  \centering
   \includegraphics[width=0.9\linewidth]{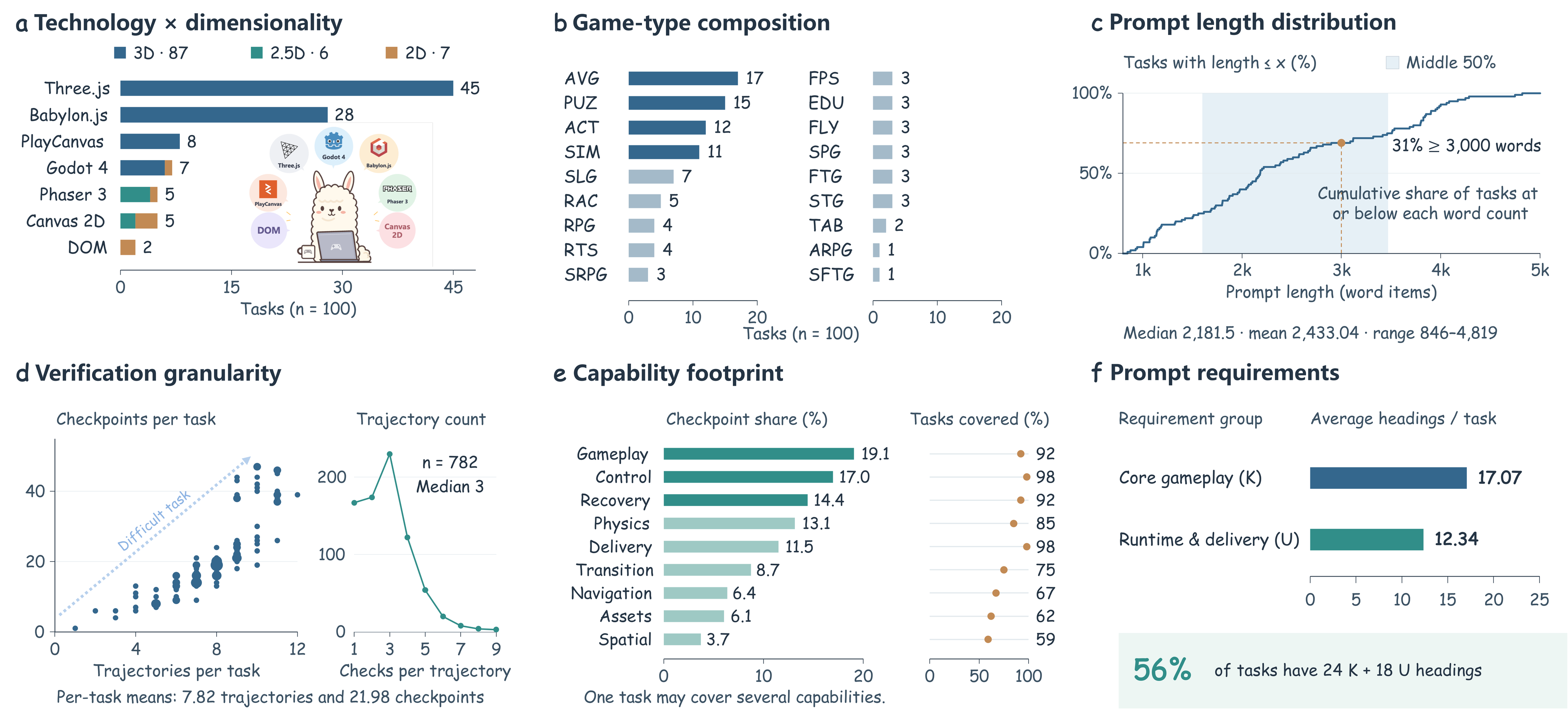}
\caption{\textbf{Benchmark statistics of UniGameBench.}
(a) Task distribution across implementation technologies and presentation dimensions.
(b) Composition of 18 game genres.
(c) Distribution of task specification lengths.
(d) Verification granularity across trajectories and checkpoints.
(e) Coverage of nine diagnostic capabilities.
(f) Core gameplay ($\mathcal{K}$) and runtime and delivery ($\mathcal{U}$) requirements.}
   \label{fig:benchmark_overview}
\end{figure*}

\textbf{UniGameBench} comprises three components: benchmark construction (Sec.\ref{sec:contracts}), skill-guided verification (Sec.\ref{sec:verification}), and evidence-grounded assessment (Sec.\ref{sec:judgment}), as shown in Fig.\ref{fig:main}. Benchmark construction defines diverse game generation tasks with explicit behavioral requirements. Skill-guided verification translates these requirements into long-horizon, visually grounded interaction trajectories organized around fine-grained checkpoints. Evidence-grounded assessment then evaluates functional correctness against the requirements using visual observations of gameplay behavior and state transitions. Game generation and verification remain independent throughout: generation produces game artifacts, while verification actively tests their functionality without modifying the implementations.

\subsection{Benchmark Construction}
\label{sec:contracts}

\textbf{Collaborative Task Design.} UniGameBench adopts a human-led, agent-assisted construction process involving three human task designers and five independent human reviewers. The designers define game concepts, visual styles, core mechanics, and intended player experiences, while agents assist in refining task specifications. The reviewers assess the accuracy and completeness of game generation requirements. Each task integrates creative specifications with explicit behavioral requirements, preserving implementation flexibility while enabling systematic functional evaluation.

\textbf{Requirement-aligned task contracts.} To specify games as complex interactive systems, each task organizes its requirements into three complementary groups: creative brief ($\mathcal{C}$), core gameplay ($\mathcal{K}$), and runtime delivery ($\mathcal{U}$). The creative brief specifies the game's visual style, art direction, genre, and target engine. Core gameplay requirements define the mechanics, controls, objectives, and state transitions governing player interactions, while runtime delivery requirements specify execution environments, interface behavior, and artifact constraints. Formally, each task is represented as
\begin{equation}
    \mathcal{T}_i =
    \bigl(\mathcal{C}_i, \mathcal{K}_i, \mathcal{U}_i\bigr),
\end{equation}
where $\mathcal{C}_i$ denotes the creative specification, and $\mathcal{K}_i$ and $\mathcal{U}_i$ represent the corresponding requirement sets. As shown in Fig.~\ref{fig:benchmark_overview}$(f)$, each task contains an average of 17.07 core gameplay and 12.34 runtime delivery requirement headings. Together, these requirements characterize the expected behavior of a complete game system, including interactions among mechanics, state progression, and execution constraints. The resulting task contracts provide a shared reference for game generation and independent verification, enabling functional correctness to be assessed through observable interactions without modifying the generated artifacts.

\textbf{Task space and diversity.} UniGameBench comprises 100 tasks across 18 game genres, 7 implementation technologies, and 3 presentation dimensions, as shown in Fig.~\ref{fig:benchmark_overview}$(a,b)$. The benchmark encompasses a broad range of gameplay paradigms, including adventure, puzzle-solving, action, simulation, and strategy, implemented across diverse engines and rendering frameworks. These tasks involve interconnected mechanics, multi-stage objectives, and persistent game states, requiring the generation of coherent interactive systems. Each specification provides detailed descriptions of visual aesthetics, gameplay mechanics, and delivery constraints. As illustrated in Fig.~\ref{fig:benchmark_overview}$(c)$, specification lengths range from 846 to 4,819 words, with a median of 2,181.5 words, reflecting the varying scope and complexity of game requirements.

\subsection{Skill-Guided Verification}
\label{sec:verification}

\textbf{Hierarchical verification structure.}
UniGameBench organizes verification into tasks, trajectories, and checkpoints. Each task is associated with multiple interaction trajectories, each specifying a multi-stage scenario for testing the generated game. Each trajectory is paired with an execution skill that guides a verification subagent through the scenario and a set of checkpoints for assessing the observed behavior. For task $\mathcal{T}_i$, this hierarchy is summarized as
\begin{equation}
\begin{aligned}
    \mathcal{T}_i
    &\;\longrightarrow\;
    \{\tau_{ij}\}_{j=1}^{N_i} \quad
    \tau_{ij}
    \;\longrightarrow\;
    \{c_{ijk}\}_{k=1}^{M_{ij}},
\end{aligned}
\label{eq:verification_hierarchy}
\end{equation}
where $N_i$ is the number of trajectories for task $\mathcal{T}_i$, and $M_{ij}$ is the number of checkpoints within trajectory $\tau_{ij}$.  Each checkpoint assesses a specific capability, with trajectory and checkpoint counts determined by task design. As shown in Fig.~\ref{fig:benchmark_overview}(d), UniGameBench contains 782 trajectories and 2,198 checkpoints across 100 tasks, averaging 7.82 trajectories and 21.98 checkpoints per task.

\textbf{From requirements to checkpoints.}
The task contract provides the behavioral targets for verification.
Each checkpoint specifies the required test conditions, the relevant
interaction, and the observable outcome needed for a positive judgment.
Checkpoints with sequential dependencies are grouped into a trajectory,
allowing earlier interactions to establish the states required by later
checks.
A single interaction can support multiple judgments when it exposes
distinct behavioral properties, such as collision response and collision
feedback.
Each checkpoint is assigned to one diagnostic capability according to
the property assessed by its criterion.
The resulting trajectories and checkpoint criteria provide a common
verification specification across evaluated model--harness configurations.

\textbf{Skill-guided trajectory design.}
Each trajectory is paired with an execution skill specifying entry conditions, interaction strategies, stage completion criteria, evidence requirements, and recovery procedures. Actions establish conditions for subsequent checks, preserving dependencies across stages. For example, a driving trajectory links movement, steering, collision, recovery, and resumed driving: collision both tests a mechanic and creates the state needed to assess recovery. The verifier confirms observed outcomes before advancing and, where applicable, contrasts valid and invalid interactions to distinguish enforced constraints from functional failures.

During execution, the subagent uses the current visual observation of the game state to assess the entry conditions of the active stage and select the next input sequence, enabling vision-guided adaptive interaction.
The execution skill guides this decision through its interaction
strategy, completion criteria, and recovery procedures.
After each action window, the resulting observation determines whether
the executor continues the current stage, advances to the next stage,
or follows a recovery procedure.

\textbf{Capability-specific checkpoints.}
Within a trajectory, checkpoints separate diagnostic judgments while retaining the shared interaction history.
In the driving example, separate checkpoints assess steering control ($\capbadge{C}{green!12}{green!45!black}$), physical contact ($\capbadge{P}{orange!15}{orange!65!black}$), collision feedback ($\capbadge{A}{pink!15}{red!55!black}$), and recovery of driving ($\capbadge{R}{yellow!20}{yellow!45!black}$). This decomposition preserves the behavioral chain without reducing the entire run to a single win/loss outcome. UniGameBench uses nine capability categories, table~\ref{tab:capabilities} defines their observable scope, and Fig.~\ref{fig:benchmark_overview}($e$) shows their distribution.
\input{src/capability_table}

\input{src/main_table}

\textbf{Execution-Review verification.}
UniGameBench uses two subagents with complementary roles for each trajectory to verify: an execution agent that interacts with the game and collects evidence, and a review agent that independently assesses the recorded evidence.
Both agents follow the same task specification, execution skill, and checkpoint criteria.
This separation combines adaptive gameplay exploration with evidence-based review, while keeping the generated implementation unchanged.

\textbf{Trajectory execution and evidence collection.}
The execution subagent receives the game artifact, task specification, trajectory, execution skill, and permitted interaction tools. It constructs the required test conditions through normal game interactions, including deliberate failures and recovery, while retaining stage history and evidence in a shared game session.
Execution proceeds through bounded action-observation windows:
\begin{equation}
    o_t
    \;\xrightarrow{\text{plan}}\;
    (u_t, B_t, q_t)
    \;\xrightarrow{\text{execute}}\;
    (\hat{u}_t, o_{t+1}),
    \label{eq:interaction_window}
\end{equation}
where $o_t$ is the current observation, $u_t$ is a planned input sequence, $B_t$ bounds its execution duration, and $q_t$ specifies an early stopping condition.
The executor delivers the sequence without intermediate model calls, releases inputs when the window ends, and records the delivered actions $\hat{u}_t$ and resulting observations with timestamps.
The resulting trace preserves test conditions, executed actions, timestamped visual observations, and gameplay outcomes for subsequent visually grounded evidence review, without modifying the game implementation or simulation rules.

\textbf{Independent evidence review.}
After execution, the review subagent examines the recorded trace, including timestamped visual observations and corresponding interaction actions, against the task specification, execution skill, and checkpoint criteria. It does not interact with the game and is not provided with the execution agent's proposed judgments or explanations.
For each checkpoint, it determines whether the evidence establishes the required preconditions, actions, and outcomes, distinguishing demonstrated satisfaction from observed violations and insufficient evidence.
Its judgments cite supporting records from the trace, preserving the temporal and causal relationships required by each criterion.

\subsection{Vision-Grounded Evidence Assessment}
\label{sec:judgment}

\textbf{Checkpoint-level judgments.}
UniGameBench evaluates game functionality through binary checkpoint judgments. Each checkpoint receives \textbf{YES} if the required behavior is successfully demonstrated. Judgments are based on observed interactions, including player actions, game responses, and state transitions. This enables fine-grained assessment of individual mechanics and their behavior within multi-stage gameplay. Each judgment cites the interaction records supporting its decision, grounding the assessment in observable game behavior, while leaving the generated artifacts unchanged.

\textbf{Evaluation metrics.}
We measure functional correctness using the checkpoint pass rate.
Following the verification hierarchy in Eq.~\ref{eq:verification_hierarchy}, let $y_{ijk}\in\{\mathrm{YES},\mathrm{NO}\}$ denote the judgment of checkpoint $c_{ijk}$ in trajectory $\tau_{ij}$.
The score for task $\mathcal{T}_i$ is
\begin{equation}
    S_i =
    \frac{
        \sum_{j=1}^{N_i}
        \sum_{k=1}^{M_{ij}}
        \mathbb{I}\!\left(y_{ijk}=\mathrm{YES}\right)
    }{
        \sum_{j=1}^{N_i} M_{ij}
    },
\end{equation}
where $\mathbb{I}(\cdot)$ is the indicator function.
For the benchmark task set $\mathcal{D}$, the overall score is the checkpoint-weighted average of task scores:
\begin{equation}
    S_{\mathrm{overall}} =
    \frac{
        \sum_{i=1}^{|\mathcal{D}|}
        \left(\sum_{j=1}^{N_i} M_{ij}\right) S_i
    }{
        \sum_{i=1}^{|\mathcal{D}|}
        \sum_{j=1}^{N_i} M_{ij}
    }.
\end{equation}
Pass rates can also be computed separately for each diagnostic capability to characterize functional performance across categories. We additionally report task-level playability, defined as successful launch in the specified runtime environment.

%% file: src/capability_table.tex
\begin{table}[t]
\centering
\caption{Nine diagnostic capabilities covering 2,198
verification checkpoints. Each checkpoint is assigned to
one capability based on the behavior or delivery condition
it assesses.}
\label{tab:capabilities}
\footnotesize
\setlength{\tabcolsep}{3pt}
\renewcommand{\arraystretch}{1.12}

\begin{tabularx}{\columnwidth}{
  @{}l
  >{\raggedright\arraybackslash}X
  r@{}
}
\toprule
\textbf{Capability} & \textbf{Observable Scope} & \textbf{\#} \\
\midrule

\capbadge{S}{blue!12}{blue!65!black} Spatial
& Layout, object placement, physical accessibility
& 82 \\

\capbadge{C}{green!12}{green!45!black} Control
& Input response, target selection, camera control
& 373 \\

\capbadge{P}{orange!15}{orange!65!black} Physics
& Motion, gravity, collisions, physical responses
& 289 \\

\capbadge{G}{violet!12}{violet!65!black} Gameplay
& Rules, objectives, success or failure triggers
& 419 \\

\capbadge{N}{cyan!13}{cyan!50!black} Navigation
& Traversal, pathfinding, pursuit, obstacle avoidance
& 140 \\

\capbadge{A}{pink!15}{red!55!black} Assets
& Visuals, animations, audio cues for game events
& 133 \\

\capbadge{T}{purple!12}{purple!65!black} Transition
& Scene/mode changes, state persistence, lifecycle
& 192 \\

\capbadge{R}{yellow!20}{yellow!45!black} Recovery
& Failure recovery, interruption handling, retry/restart 
& 317 \\

\capbadge{D}{gray!17}{black!70} Delivery
& Entry points, resources, launch, playable access
& 253 \\

\bottomrule
\end{tabularx}
\end{table}

%% file: src/main_table.tex
\begin{table*}[t]
\centering
\caption{UniGameBench results under the high-effort setting.
Models are sorted by descending overall checkpoint pass rate (Score) within each harness.
\textbf{Boldface} and \underline{underlining} indicate the highest and second-highest values for each metric within the same harness.}

\label{tab:results-by-capability}
\small
\setlength{\tabcolsep}{3.5pt}
\renewcommand{\arraystretch}{1.15}
\resizebox{\textwidth}{!}{%
\begin{tabular}{@{}ll *{11}{c}@{}}
\toprule
\multirow{2}{*}{\textbf{Harness}}
& \multirow{2}{*}{\textbf{Model}}
& \multicolumn{9}{c}{\textbf{Diagnostic capability} (\%)}
& \multicolumn{2}{c}{\textbf{Overall} (\%)} \\
\cmidrule(lr){3-11}
\cmidrule(l){12-13}
& &
  Spatial
& Control
& Physics
& Gameplay
& Navigation
& Assets 
& Transition
& Recovery 
& Delivery
& Playability
& Score \\
\midrule

\multirow{8}{*}{\texttt{Claude Code}}
& Claude Opus 5
& \textbf{78.0}
& \textbf{88.5}
& \textbf{85.1}
& \textbf{76.4}
& \textbf{75.0}
& \textbf{74.4}
& \textbf{78.1}
& \textbf{79.5}
& \textbf{87.4}
& 93.0 & \textbf{81.3} \\

& Kimi K3
& \underline{76.8}
& \underline{83.9}
& \underline{73.4}
& \underline{67.3}
& \underline{66.4}
& \underline{66.9}
& \underline{73.4}
& \underline{72.9}
& \underline{87.0}
& \underline{95.0}
& \underline{74.8} \\

& GPT-5.6 Sol
& 72.0 & 82.8 & 71.3 & 62.1 & 58.6
& 62.4 & 67.2 & 68.1 & 79.4
& 92.0 & 70.3 \\

& Qwen 3.8 Max
& 73.2 & 79.1 & 73.0 & 62.3 & 63.6
& 63.2 & 67.2 & 65.9 & 81.0
& 92.0 & 70.2 \\

& DeepSeek V4 Pro
& 64.6 & 60.6 & 62.3 & 56.8 & 50.0
& 51.1 & 58.3 & 58.4 & 64.0
& \textbf{99.0} & 58.9 \\

& GLM 5.2
& 61.0 & 63.3 & 65.7 & 53.2 & 48.6
& 42.9 & 53.1 & 55.8 & 66.8
& \textbf{99.0} & 57.9 \\

& DeepSeek V4 Flash
& 56.1 & 63.5 & 57.4 & 49.4 & 45.7
& 47.4 & 51.6 & 54.3 & 64.8
& 89.0 & 55.4 \\

& MiniMax M3
& 61.0 & 61.9 & 59.2 & 50.1 & 44.3
& 38.3 & 46.9 & 54.3 & 67.2
& 88.0 & 54.9 \\

\midrule

\multirow{7}{*}{\texttt{Codex}}
& Claude Opus 5
& \textbf{82.9}
& \textbf{88.5}
& \textbf{82.4}
& \textbf{74.2}
& \textbf{73.6}
& \textbf{75.9}
& \textbf{78.1}
& \textbf{78.2}
& \textbf{88.9}
& \textbf{96.0}
& \textbf{80.7} \\

& Kimi K3
& \underline{75.6}
& \underline{83.6}
& \underline{77.2}
& \underline{69.9}
& 63.6
& \underline{69.9}
& \underline{70.3}
& \underline{73.2}
& \underline{85.4}
& \underline{94.0}
& \underline{75.3} \\

& DeepSeek V4 Pro
& \underline{75.6}
& 83.1 & 72.7 & 64.0
& \underline{65.0}
& 63.9 & 69.3 & 70.7 & 82.2
& 92.0 & 72.4 \\

& Qwen 3.8 Max
& 72.0 & 78.3 & 71.6 & 64.7 & 61.4
& 61.7 & 69.3 & 65.0 & 78.3
& 93.0 & 69.8 \\

& MiniMax M3
& 64.6 & 68.9 & 60.9 & 53.2 & 52.9
& 52.6 & 55.7 & 59.3 & 69.2
& 90.0 & 60.2 \\

& DeepSeek V4 Flash
& 62.2 & 66.0 & 62.6 & 52.3 & 50.7
& 51.9 & 57.3 & 55.8 & 70.8
& 90.0 & 59.3 \\

& GLM 5.2
& 61.0 & 66.5 & 60.9 & 49.2 & 49.3
& 51.9 & 56.2 & 53.3 & 69.2
& 88.0 & 57.8 \\

\bottomrule
\end{tabular}%
}
\end{table*}

%% file: src/Evaluation.tex
\section{Evaluation}

\subsection{Experimental Setup}
\label{sec:experimental_setup}

\begin{figure*}[ht]
  \centering
   \includegraphics[width=\linewidth]{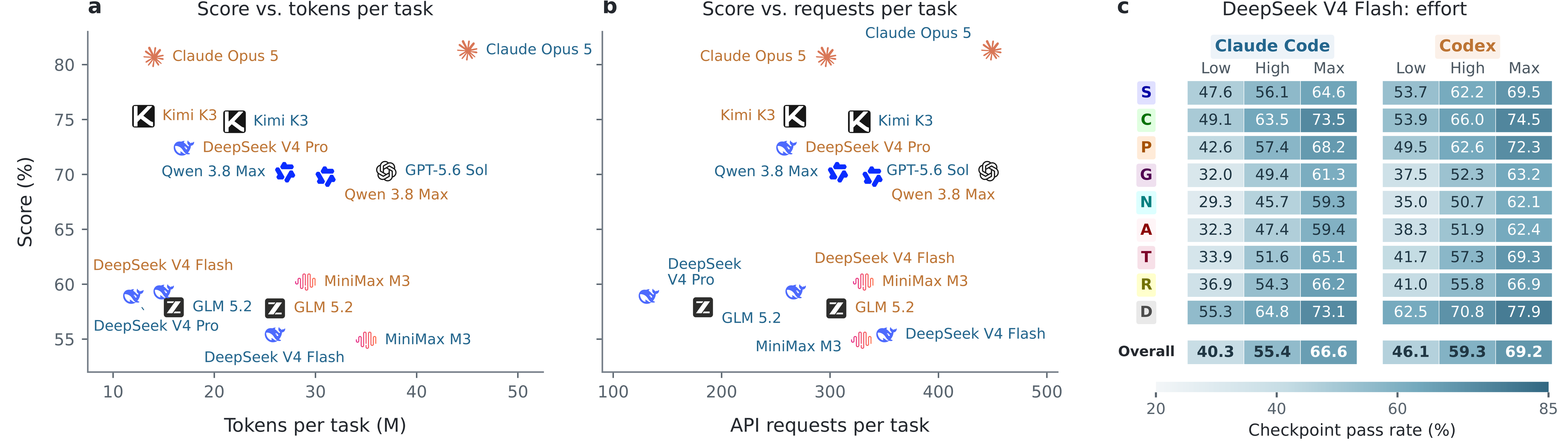}
\caption{\textbf{Generation efficiency and reasoning-effort comparison on UniGameBench.}
(a,b) Overall checkpoint pass rate versus mean generation tokens and API requests per task, respectively. \textcolor[HTML]{25668E}{Blue} and
\textcolor[HTML]{BE7435}{orange} labels denote the
\textcolor[HTML]{25668E}{Claude Code} and
\textcolor[HTML]{BE7435}{Codex} harnesses, respectively.
(c) DeepSeek V4 Flash checkpoint pass rates across nine diagnostic capabilities under Low, High, and Max reasoning effort. Capability tags follow Table~\ref{tab:capabilities}.}

   \label{fig:cost}
\end{figure*}

\textbf{Harness and Model.}
We compare Claude Code v2.1.280~\citep{anthropic2025claudecode} and Codex CLI v0.153.0~\citep{openai2025codexcli} through Harbor's respective agent integrations. Both harnesses operate on the same task environments and delivery requirements. Generation uses the \texttt{high} reasoning-effort setting where supported; this setting is passed through each harness's native configuration and does not imply identical inference budgets across models. The comparison covers Claude Opus 5, GPT-5.6 Sol, Kimi K3~\citep{team2026kimi}, Qwen 3.8 Max~\citep{qwen3.8}, DeepSeek V4 Pro~\citep{deepseekai2026deepseekv4}, DeepSeek V4 Flash~\citep{deepseekai2026deepseekv4}, GLM 5.2~\citep{glm5team2026glm5vibecodingagentic}, and MiniMax M3~\citep{chen2026minimax}. Model access uses the configured API providers, with interface adapters where required for harness compatibility.

\textbf{Evaluation Configuration.}
For evaluation, both trajectory execution and independent evidence review use Claude Code~\citep{anthropic2025claudecode} with Claude Opus 5 through an Anthropic-compatible API, at default reasoning effort. Each model response is capped at 65,536 output tokens, with at most two client retries per API request. Execution and evidence review use fixed budgets of 2,400\,s and 1,200\,s, respectively, without adaptive extensions.
Evaluation criteria, observation permissions, retry eligibility, and result-selection rules are fixed before evaluation.
Up to three additional executions and three reviews per execution
are permitted under retry conditions.
The reported judgment is determined by execution selection and
review-conflict rule, rather than the highest score across attempts.
Each execution starts from the prescribed initial game state;
evidence from different executions is not combined to establish
a checkpoint.

\textbf{Evaluation Protocol.}
We use Harbor v0.23.0~\citep{Harbor_Framework} to orchestrate game generation across the 100 benchmark tasks in isolated containers. Each task provides the same specification and initial resources across configurations, with a generation limit of 24 hours, 4 CPU cores, and 8\,GiB of memory. Agent timeouts, tool failures, and unmet test prerequisites trigger bounded retries under the predefined protocol.
If repeated executions still fail to collect the required interaction evidence and the review subagent cannot reach a judgment, the checkpoint is mapped to \textbf{NO} for scoring but remains explicitly recorded as an evaluation exception, rather than a confirmed game defect.
We assess the reliability of subagent judgments in Sec.~\ref{sec:judge_validation} and examine the frequency of agent-related evaluation exceptions in Sec.~\ref{sec:diagnostic_analysis}.

\subsection{Agreement with Human Evaluation}
\label{sec:judge_validation}

We assess the reliability of the execution--review pipeline
through a human evaluation covering 300 checkpoints across
all nine diagnostic capabilities. Two human reviewers
independently interact with the generated games and
verify checkpoint satisfaction against the task requirements
and predefined criteria, without access to the evaluation
subagents' judgments. Each reviewer assigns a binary
YES/NO label based on firsthand gameplay observations,
with disagreements resolved through discussion to establish
reference labels. As shown in Table~\ref{tab:judge_agreement},
the high agreement with human judgments supports the
reliability of the proposed evaluation pipeline in
assessing game functionality.

\begin{table}[t]
\centering
\caption{Checkpoint-level agreement with human judgments. Execution + Review denotes the combined evaluation pipeline comprising the execution and review subagents.}

\label{tab:judge_agreement}
\small
\begin{tabular}{@{}lrr@{}}
\toprule
\textbf{Comparison} & \textbf{Agreed / Total} & \textbf{Agreement} \\
\midrule
Human $\leftrightarrow$ Human           & 296 / 300 & 98.7\% \\
Execution + Review $\leftrightarrow$ Human & 289 / 300 & 96.3\% \\
\bottomrule
\end{tabular}
\end{table}

\subsection{Functional Performance}
\label{sec:results_analysis}

\textbf{Model-level performance.}
Table~\ref{tab:results-by-capability} shows substantial variation in functional correctness across models.
Claude Opus 5 achieves the highest overall score under both harnesses, reaching 81.3\% with Claude Code and 80.7\% with Codex, and leads all nine diagnostic capabilities within each harness.
Kimi K3 ranks second at 74.8\% and 75.3\%, respectively, with gaps of 6.5 and 5.4 percentage points.
High launch success rates can coexist with low
checkpoint pass rates.
Under Claude Code, DeepSeek V4 Pro and GLM 5.2 both achieve 99.0\% playability, while their checkpoint scores are 58.9\% and 57.9\%.
Across all evaluated configurations, Gameplay, Navigation, and Assets score below both Control and Delivery.
Even Claude Opus 5 under Claude Code reaches 76.4\%, 75.0\%, and 74.4\% in these three capabilities, compared with 88.5\% in Control, revealing persistent gaps in gameplay logic, navigation behavior, and presentation feedback. The results reveal a persistent gap between launchability and functional completeness, with gameplay logic, navigation, and presentation feedback emerging as common weaknesses across models.

\textbf{Harness-level performance.}
Comparisons across the seven shared models reveal model-dependent sensitivity to the generation harness.
Switching from Claude Code to Codex raises DeepSeek V4 Pro from 58.9\% to 72.4\%, the largest observed gain of 13.5 percentage points.
MiniMax M3 and DeepSeek V4 Flash improve by 5.3 and 3.9 points, respectively.
For all three models, the improvement extends to every diagnostic capability.
Claude Opus 5, Qwen 3.8 Max, and GLM 5.2 show smaller score reductions of 0.6, 0.4, and 0.1 points, respectively.
Harness choice also changes relative model rankings.
Qwen 3.8 Max outperforms DeepSeek V4 Pro under Claude Code, whereas DeepSeek V4 Pro achieves the higher score under Codex. Harness-dependent changes in model rankings motivate evaluating game-generation systems at the model--harness level.

\subsection{Generation Efficiency and Reasoning Effort}
\begin{figure*}[ht]
  \centering
   \includegraphics[width=\linewidth]{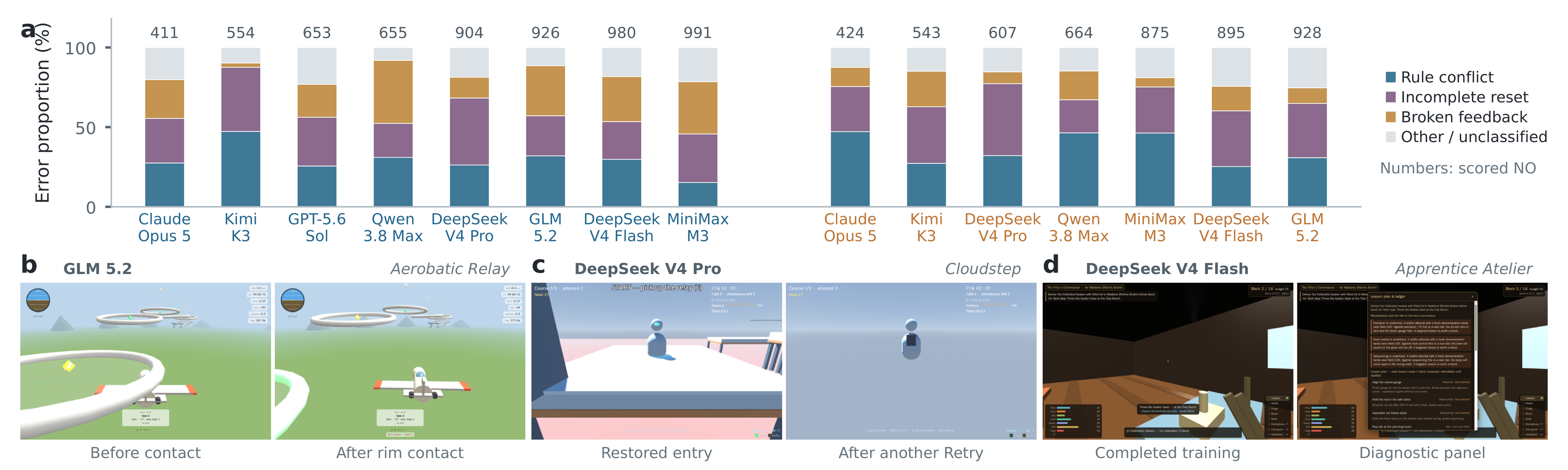}
\caption{\textbf{Case studies and diagnostic analysis of generated games.}
(a) Illustrative error composition among non-passing checkpoints. \textcolor[HTML]{25668E}{Blue} and
\textcolor[HTML]{BE7435}{orange} labels denote the
\textcolor[HTML]{25668E}{Claude Code} and
\textcolor[HTML]{BE7435}{Codex} harnesses, respectively. 
(b) GLM 5.2's Aerobatic Relay grants gate progress despite penalizing rim contact.
(c) DeepSeek V4 Pro's Cloudstep restores the visible course entry after Retry, but subsequent falls no longer trigger fall accounting or respawn.
(d) DeepSeek V4 Flash's Apprentice Atelier completes
training, yet its diagnostic guidance displays undefined
values and \texttt{NaN}. All three games were generated
with Claude Code.}
\label{fig:diagnostic_analysis}
\end{figure*}

\textbf{Token usage.}
Figure~\ref{fig:cost}(a) relates checkpoint pass rate to mean generation token consumption per task.
Claude Opus 5 with Codex achieves 80.7\% using approximately 14 million tokens per task, compared with 81.3\% at approximately 45 million tokens with Claude Code.
This corresponds to roughly 69\% lower token consumption for a 0.6-point score difference.
Kimi K3 exhibits a similar efficiency advantage with Codex, increasing its score from 74.8\% to 75.3\% while reducing token consumption from approximately 22 million to 13 million per task.
DeepSeek V4 Pro exhibits a different trade-off, attaining its higher Codex score with increased consumption of approximately 17 million tokens per task, compared with 12 million under Claude Code. The observed trade-offs show that model--harness selection can substantially reduce token consumption at comparable functional quality.

\textbf{Response turns.}
We use the mean number of generation API requests per task in Fig.~\ref{fig:cost}(b) as a proxy for response turns.
Claude Opus 5 uses approximately 296 requests per task with Codex and 449 with Claude Code, a reduction of roughly 34\% alongside comparable checkpoint scores.
For DeepSeek V4 Pro, the 13.5-point score gain with Codex accompanies an increase from approximately 133 to 260 requests per task.
GLM 5.2 also uses more requests with Codex, increasing from approximately 183 to 306, while its score remains similar at 57.8\% versus 57.9\%.

\textbf{Reasoning effort.}
Figure~\ref{fig:cost}(c) evaluates DeepSeek V4 Flash under the Low, High, and Max reasoning-effort settings.
Its overall score increases from 40.3\% to 55.4\% and 66.6\% with Claude Code, and from 46.1\% to 59.3\% and 69.2\% with Codex.
The Low-to-Max gains are 26.3 and 23.1 percentage points, respectively, with monotonic improvements across all nine capabilities in both harnesses. For DeepSeek V4 Flash, higher reasoning effort is consistently associated with higher checkpoint pass rates across all nine diagnostic capabilities under both harnesses.

\subsection{Case Studies and Diagnostic Analysis}
\label{sec:diagnostic_analysis}

We conduct a post-hoc diagnostic analysis of checkpoints scored \textbf{NO}, together with their associated trajectories and generated artifacts. An LLM judge assists with error categorization, while manual inspection of gameplay evidence and delivered implementations supports the case studies. As shown in Fig.~\ref{fig:diagnostic_analysis}(a), among 11,010 NO judgments,
rule conflict, incomplete reset, and broken feedback
account for approximately 31.7\%, 31.2\%, and 19.4\%,
respectively, with the remaining 17.7\% categorized as
Other/unclassified. This group includes identified
evidence-collection and review errors by the two subagents,
which account for 0.44\% of all NO judgments, providing further support for the credibility of the evaluation results and the reliability of the overall evaluation pipeline.

\textbf{Rule conflict.}
GLM 5.2's \emph{Aerobatic Relay} awards clean-gate credit after rim
contact, advancing gate progress from 1 to 2 while reducing hull
health from 100 to 64 (Fig.~\ref{fig:diagnostic_analysis}(b)).
Source inspection identifies overlapping collision and crossing
predicates that violate the required clean-crossing condition.

\textbf{Incomplete reset.}
DeepSeek V4 Pro's \emph{Cloudstep} exhibits a fall-handling failure
after Retry despite successful handling in the initial run.
The player falls below $y=-600$ with a zero fall counter and an
active game state, revealing incomplete behavioral restoration
(Fig.~\ref{fig:diagnostic_analysis}(c)).

\textbf{Broken feedback.}
DeepSeek V4 Flash's \emph{Apprentice Atelier} updates precision
after training ($28\rightarrow36.8$), but its diagnostic panel
outputs \texttt{undefined} and \texttt{NaN}, making the required
state-dependent risk guidance unusable
(Fig.~\ref{fig:diagnostic_analysis}(d)).

These cases reveal inconsistent rule enforcement, incomplete behavioral
restoration, and unreliable state-dependent feedback as recurring
weaknesses in generated games.

\section{Conclusion}
\label{sec:conclusion}

We introduce UniGameBench, a unified benchmark for assessing the functional correctness of LLM-generated games across diverse tasks, genres, and implementation technologies. The benchmark combines skill-guided gameplay trajectories, vision-guided interaction, and independent review of visual and interaction evidence to produce fine-grained checkpoint judgments grounded in observed gameplay behavior and state transitions. Our experiments reveal persistent challenges in gameplay logic, navigation, and visual feedback, even as generated games achieve high launch success. Performance and generation efficiency vary across model--harness
configurations, and our reasoning-effort ablation shows consistent gains across capabilities under increased effort.

\section*{LLM Usage Statement}

Large language models (LLMs) were used to assist with language polishing and improving the clarity of the manuscript. In addition, LLMs were employed as part of the benchmark construction and evaluation pipeline, as described in Sections 3 and 4. Specifically, task specifications were developed through a human-led, LLM-assisted process, with human reviewers assessing their accuracy and completeness. During evaluation, LLM-based subagents performed skill-guided gameplay interactions, collected interaction evidence, and independently reviewed the recorded evidence against predefined checkpoint criteria. The authors were responsible for the research design, experimental methodology, result analysis, and final manuscript.

%% file: appendix.tex
\clearpage
\onecolumn
\maketitle
\appendix

\startcontents[appendices]

\begingroup
\setcounter{tocdepth}{2}
\section*{Appendix Contents}
\printcontents[appendices]{}{1}{}
\endgroup

\textbf{Reading guide.}
This appendix provides additional methodological details, benchmark artifacts, and worked examples supporting the main paper. Appendix~\ref{app:design_rationale} analyzes the limitations of existing game-generation benchmarks and articulates UniGameBench's core innovations and the verification challenges it addresses. Appendix~\ref{app:temporal_alignment} formalizes how recorded actions, observations, domain-specific timestamps, and source provenance support auditable independent review. Appendix~\ref{app:skill_design} presents the expanded instruction prompts for the three reusable skills used in benchmark construction. Appendix~\ref{app:task_inventory} lists the complete set of 100 tasks alongside the scale of their corresponding verification protocols. Appendix~\ref{app:representative_task} details a representative task specification together with its interaction trajectories, checkpoints, and diagnostic capability assignments. Finally, Appendix~\ref{app:judge_examples} traces a complete verification execution through intermediate gameplay observations and independent evidence review to illustrate how the protocol arrives at a checkpoint judgment.

\twocolumn
\appendix
\section{Methodological Contributions}
\label{app:design_rationale}

UniGameBench evaluates whether a generated game satisfies its behavioral requirements throughout gameplay, encompassing interactions among mechanics, progression, and recovery. Its primary contribution lies in integrating requirement-aligned trajectories, capability-specific checkpoints, and independently auditable execution evidence across heterogeneous implementation technologies. While interactive testing and capability analysis have been explored in prior literature, our key distinction lies in synthesizing these components into an explicit, unified verification protocol.

Table~\ref{tab:benchmark_positioning} summarizes the key methodological differences between UniGameBench and existing evaluation suites. While prior benchmarks address complementary questions regarding game quality, systematic verification of end-to-end behavioral requirements across interactive play remains underexplored. Accordingly, in the following discussion, we highlight the distinctive design choices of UniGameBench that differentiate it from previous game generation benchmarks.

\begin{table*}[t]
\centering
\caption{Methodological comparison between representative game-development benchmarks and UniGameBench.}
\label{tab:benchmark_positioning}
\small
\setlength{\tabcolsep}{4pt}
\renewcommand{\arraystretch}{1.16}
\begin{tabularx}{\textwidth}{@{}>{\raggedright\arraybackslash}p{.18\textwidth}>{\raggedright\arraybackslash}X>{\raggedright\arraybackslash}X@{}}
\toprule
\textbf{Benchmark} & \textbf{Reported evaluation emphasis} & \textbf{UniGameBench emphasis} \\
\midrule
GameDevBench~\cite{chi2026gamedevbench} & Tutorial-derived Godot repository tasks and task-specific tests. & Complete generated games and dependencies between their behavioral requirements. \\
GameCraft-Bench~\cite{luo2026gamecraftbench} & Submitted demonstrations replayed into visual evidence for rubric judging. & Evaluator-guided construction of required test conditions under fixed criteria. \\
PlaytestArena~\cite{huang2026gui_play2code} & GUI playtesting with observable binary rubrics and feedback for refinement. & Explicit multi-stage trajectories and separate review of preserved checkpoint evidence. \\
GameLogicBench~\cite{che2026gamelogicbench} & Deterministic tick assertions, scenario variations and mutant-based evaluator calibration. & Behavioral verification across heterogeneous runtime artifacts using visual evidence and task-specified read-only state interfaces. \\
GameXpert-Bench~\cite{chen2026gamexpertbench} & Generation, repair and optimization tracks, including dynamic functional checks. & A diagnostic protocol linking prerequisites, delivered actions and intermediate consequences. \\
OCTAVE~\cite{li2026octave} & Capability-organized generation with requirement-level static source review. & Capability judgments grounded in exercised runtime behavior. \\
\bottomrule
\end{tabularx}
\end{table*}

\subsection{Three Design Choices and Why They Matter}

\textbf{Preserve behavioral dependencies.}
A final screenshot cannot establish how a state was reached. UniGameBench uses trajectories to retain prerequisites, actions and consequences, while checkpoints separately judge the behaviors exposed by that history. In the Cloudstep case, the five-fall rule works before Retry, but recovery fails afterward. Keeping these observations together identifies a lifecycle defect without incorrectly rejecting the earlier working mechanic.

\textbf{Adapt interactions while fixing requirements.}
Generated games can differ in geometry, presentation and timing. The verifier therefore adapts its actions to establish the specified conditions, rather than requiring one physical input sequence to suit every implementation. Execution skills constrain this adaptation through stages and evidence obligations. The task contract and checkpoint criteria remain fixed for the execution; unsuccessful exploration and missing prerequisites remain distinguishable from demonstrated game failures.

\textbf{Separate collection from evidence review.}
A delivered input does not prove eligibility or its intended effect, and an execution agent's first interpretation may be premature. Independent review inspects the recorded conditions and outcomes against the same criteria. Source bindings, event references, domain-specific timestamps, and citation-delivery checks make the entire adjudication pipeline end-to-end auditable.

\section{Additional Evaluation Details: Temporal Alignment and Provenance}
\label{app:temporal_alignment}

Reliable trajectory verification requires associating each input with the pre-action game state, the resulting behavioral transition, and the artifacts inspected during offline adjudication. To achieve this without re-running a live game environment during review, UniGameBench records an append-only execution timeline enriched with source bindings, domain-specific timestamps, and delivery receipts. This section formalizes the recorded data structures, timing semantics, and automated integrity checks underlying our verification protocol.

\subsection{Execution Identity and the Event Journal}
\label{app:execution_identity}

Let $\sigma=(i,j,a)$ uniquely identify a task $i$, a trajectory $j$, and a source verification run $a$, bound to the target game artifact and frozen task contract. This execution context is stored at the run directory and manifest level rather than duplicated across individual records. Within a single run $\sigma$, an in-game retry counter $r$ may increment across multiple attempts; however, neither in-game retries nor client API retries permit pooling evidence across distinct source executions $\sigma$.

Each logged record in the append-only event journal is represented as
\begin{equation}
 e_{\ell}=\bigl(\ell,\kappa_{\ell},h^{\mathrm{log}}_{\ell},
 v_{\ell},\mathcal{R}_{\ell}\bigr),
 \label{eq:app_event_record}
\end{equation}
where $\ell$ is a monotonically increasing journal sequence number, $\kappa_{\ell}$ is the event type (e.g., input dispatch, state observation, or telemetry capture), $h^{\mathrm{log}}_{\ell}$ is the host-monotonic persistence timestamp, $v_{\ell}$ is the event payload, and $\mathcal{R}_{\ell}$ stores structural references to related records (such as \texttt{before}/\texttt{after} states, action receipts, or media files). Because asynchronous streams—such as rendered frame captures or batched telemetry—may be persisted after collection completes, journal order $\ell$ reflects persistence sequence rather than physical measurement time; each record therefore retains its native capture or receipt timestamps independently.

The reference links $\mathcal{R}_{\ell}$ induce a directed evidence graph over the event set $\mathcal{E}_{\sigma}$:
\begin{equation}
 \mathcal{G}_{\sigma}=(\mathcal{E}_{\sigma},\mathcal{L}_{\sigma}),
 \qquad
 e_{\mathrm{before}}\longrightarrow e_{\mathrm{action}}
 \longrightarrow e_{\mathrm{after}},
 \label{eq:app_evidence_graph}
\end{equation}
augmented with links to intermediate captures and phase boundaries. These edges bind causal chains within $\sigma$, enabling reviewers to trace action eligibility, execution, and post-action state transitions within the appropriate attempt context.

\subsection{Distinct Clock Domains}
\label{app:clock_domains}

Because browser runtimes, host controllers, game engines, and media recorders operate on independent clocks, UniGameBench preserves domain-native timestamps rather than forcing a single global time axis. Table~\ref{tab:clock_domains} summarizes the recorded timing quantities and their valid analytical scopes. Browser document identity is tracked via \texttt{documentTimeOrigin} alongside page-reload markers so that observations are partitioned cleanly across navigation boundaries.

\begin{table*}[t]
\centering
\caption{Timing quantities recorded across clock domains and their operational scope within UniGameBench.}
\label{tab:clock_domains}
\small
\setlength{\tabcolsep}{4pt}
\renewcommand{\arraystretch}{1.16}
\begin{tabularx}{\textwidth}{@{}>{\raggedright\arraybackslash}p{.14\textwidth}>{\raggedright\arraybackslash}p{.22\textwidth}>{\raggedright\arraybackslash}X@{}}
\toprule
\textbf{Symbol} & \textbf{Recorded quantity} & \textbf{Operational scope} \\
\midrule
$h$ & Host-monotonic seconds & Controller tool-call intervals, dispatch receipts, journal logging, and frame receipt times within the host clock domain. \\
$b$ & Browser performance milliseconds & High-resolution relative timing within a single browser document instance (\texttt{documentTimeOrigin}). \\
$f_k$ & Animation-callback timestamp & Timestamp passed to the browser animation sampling callback within the rendering loop. \\
$g_r$ & Game-reported elapsed time & Task-defined simulation or active run time, which reflects in-game pauses and attempt-level resets. \\
$p$ & Media presentation timestamp & Playback position index within an archived video or media recording. \\
$t^{\mathrm{wall}}$ & Wall-clock time & Experiment metadata and coarse scheduling context across runs. \\
\bottomrule
\end{tabularx}
\end{table*}

Elapsed durations are computed strictly within matching clock domains and document/attempt contexts:
\begin{equation}
 \Delta b=\frac{b_2-b_1}{1000},\qquad
 \Delta h=h_2-h_1,\qquad
 \Delta g_r=g_r^{(2)}-g_r^{(1)},
 \label{eq:app_distinct_durations}
\end{equation}
where $g_r$ is normalized to seconds according to the task's observation schema. Divergences among $\Delta g_r$, $\Delta h$, and $\Delta b$ directly expose lifecycle-specific timing semantics—such as an active-time clock freezing during a valid pause or resetting upon a \texttt{Retry}—which reviewers verify against the task requirements.

\subsection{Planning, Dispatch, and the Observation Gap}
\label{app:dispatch_alignment}

Each agent decision step defines an execution window:
\begin{equation}
 W_t=\bigl(o_t,U_t,B_t,Q_t\bigr)
 \longrightarrow
 \bigl(\widehat{\mathcal{U}}_t,\mathcal{M}_t,o_{t+1}\bigr),
 \label{eq:app_window}
\end{equation}
where $o_t$ is the planning observation, $U_t$ is the requested action sequence, $B_t$ is the duration budget, and $Q_t$ specifies stop or guard conditions. The system records actual dispatch receipts $\widehat{\mathcal{U}}_t$, intermediate observations $\mathcal{M}_t$, and the post-window observation $o_{t+1}$. Short native action sequences execute directly in the runtime without intermediate LLM round-trips.

Because a real-time game continues advancing during model inference, $o_t$ may precede the true pre-dispatch state. To mitigate this observation-to-action gap, actions can specify a pre-dispatch guard predicate $P_t$. Immediately prior to dispatch, the controller verifies document identity, window focus, telemetry availability, and $P_t$ on a fresh sample; if any condition fails, dispatch is aborted and logged with an explicit reason code.

Each dispatched input $u_m \in U_t$ produces a structured receipt:
\begin{equation}
 \rho_m=\bigl(u_m,I_m^{\mathrm{dispatch}},d_m,s_m\bigr),
 \qquad I_m^{\mathrm{dispatch}}=[h_m^{-},h_m^{+}],
 \label{eq:app_receipt}
\end{equation}
where $I_m^{\mathrm{dispatch}}$ is the host dispatch interval, $d_m$ indicates transport delivery, and $s_m$ records completion or stop status (alongside fine-grained key-down, hold, and key-up timings when supported by the transport). At sequence boundaries, the controller executes input-release cleanup and enforces guard-triggered halts to prevent residual inputs from leaking into terminal or modal screens. 

\subsection{Non-Atomic State Readout and Screen Capture}
\label{app:non_atomic_observation}
To support vision-grounded verification across heterogeneous visual styles without intrusive white-box instrumentation, each task's public runtime delivery contract ($\mathcal{U}_i$) specifies a lightweight, read-only state interface (e.g., \texttt{window.\_\_GAME\_STATE\_\_}, instantiated as requirement \texttt{U06} in Appendix ~\ref{app:representative_prompt}). This read-only telemetry resolves observational ambiguities that static screenshots alone cannot disambiguate---such as sampled player positions near a fall boundary, internal counters, and recorded phase-entry state. Crucially, programmatic state never replaces visual evidence: consistent with our task-design rules (Appendix~\ref{app:skill_design_role}) and delivery contracts, a self-reported state flag cannot substitute for observable rendering, collision, and feedback mechanics, and reviewers require both modalities to agree.

During a standard observation step, the controller queries programmatic game state prior to capturing a screenshot, logging two sequential host intervals:
\begin{equation}
 I_s=[h_s^{-},h_s^{+}],\qquad
 I_v=[h_v^{-},h_v^{+}],\qquad h_s^{+}\leq h_v^{-}.
 \label{eq:app_observation_intervals}
\end{equation}
From these boundaries, the protocol derives the inter-call separation $\delta_{\mathrm{sep}}$ and total observation span $\delta_{\mathrm{obs}}$:
\begin{equation}
 \delta_{\mathrm{sep}}=h_v^{-}-h_s^{+},\qquad
 \delta_{\mathrm{obs}}=h_v^{+}-h_s^{-}.
 \label{eq:app_observation_span}
\end{equation}
Explicitly recording $\delta_{\mathrm{sep}}$ and $\delta_{\mathrm{obs}}$ accounts for the inherent non-atomicity between programmatic state getters and visual rendering in live gameplay. Consequently, when evaluating fast-moving or timing-sensitive mechanics, reviewers rely on in-window intermediate traces $\mathcal{M}_t$ rather than assuming instantaneous parity between a single state payload and its paired screenshot.

\subsection{Intermediate Telemetry and Visual Coverage}
\label{app:intermediate_sampling}

When dense intra-window monitoring is enabled, a browser animation callback samples public telemetry paths at each tick $k$:
\begin{equation}
 m_k=\bigl(f_k,b_k,\tau_k^{\mathrm{read}},\mathbf{x}_k\bigr),
 \label{eq:app_callback_sample}
\end{equation}
where $f_k$ is the callback timestamp, $b_k$ is the browser read-start time, $\tau_k^{\mathrm{read}}$ is the read duration in milliseconds, and $\mathbf{x}_k$ is the vector of sampled state variables. Each capture session also records its document origin, sampling budgets, and termination reason (e.g., budget completion, focus loss, or missing fields). Within a session, intra-window timing metrics are given by
\begin{equation}
 \lambda_k=b_k-f_k,\qquad
 \eta_k=b_{k+1}-b_k,\qquad
 \tau_k^{\mathrm{read}}=b_k^{\mathrm{end}}-b_k,
 \label{eq:app_callback_timing}
\end{equation}
where $b_k^{\mathrm{end}}$ denotes read completion time, $\lambda_k$ captures callback-to-read offset, and $\eta_k$ measures actual inter-sample intervals. Inspecting $\eta_k$ and the session termination reason allows reviewers to verify temporal coverage across the input window without assuming a uniform frame rate. Similarly, optional rendered-frame streams and media recordings preserve native receipt timestamps and presentation offsets so visual evidence can be aligned with telemetry traces accurately.

\onecolumn
\raggedbottom

\section{Expanded Instruction Prompts for the Three Task-Construction Skills}
\label{app:skill_design}

To modularize benchmark construction, UniGameBench decomposes task authoring into three reusable skills: \texttt{ugb-design-task}, \texttt{ugb-refine-task}, and \texttt{ugb-review-task}. The expanded prompt templates below formalize the workflow, validation checks, and expected deliverables for each role. At invocation, each template is instantiated with task-specific mechanics, execution budgets, tool bindings, and file paths.

All three skills operate over a linked task package comprising the public specification, metadata, requirement identifiers, trajectories, checkpoint criteria, execution instructions, and translations. Specifically, \texttt{ugb-design-task} authors the initial task specification and derives its requirement-aligned trajectories and checkpoints; \texttt{ugb-refine-task} refines behavioral requirements, checkpoint evidence criteria, and cross-artifact alignment; and \texttt{ugb-review-task} independently audits the complete design package for consistency and testability prior to runtime game evaluation.

Human designers specify each game concept and invoke ugb-design-task to draft the package; ugb-refine-task assists revision; ugb-review-task produces findings that the human reviewers adjudicate. All approvals are made by human reviewers.

\subsection{Task Design}
\label{app:skill_design_role}
\begin{ugbprompt}{Prompt 1\enspace|\enspace DESIGN\\\texttt{ugb-design-task}}{ugbDesignFg}{ugbDesignBg}
\textbf{Role and objective.}
You are a game-benchmark task designer. Produce a self-contained task that tells a developer what to build, a player how to play, and an evaluator what observable behavior to verify. Preserve creative implementation freedom while making mandatory behavior sufficiently precise for independent assessment. Work within the assigned task scope and the repository's current schemas.

\textbf{1. Inspect the design context.}
Read the requested engine, runtime, presentation dimension, genre, target experience, available resources, and delivery constraints. Inspect representative existing tasks to identify conventions and avoid cosmetic variants of the same mechanic. Identify the core loop: player action, resulting change, cost, feedback, and contribution to the objective. Derive complexity from interacting systems, decisions, spatial relationships, state progression, and recovery, rather than long waits or a large volume of repetitive content. Resolve routine choices using the supplied context; identify only ambiguities that materially change the task.

\textbf{2. Write a requirement-aligned task contract.}
Organize the specification into creative brief, core gameplay, and runtime delivery. Describe the intended experience and visual direction without requiring one particular implementation. Give assessable requirements stable identifiers. For each mandatory behavior, state its prerequisite, how normal play reaches that prerequisite, the applicable input, eligibility conditions, resulting state change, readable feedback, costs, rejection conditions, and relevant boundaries. Separate mandatory requirements from optional enhancements. Specify units, coordinates, time references, or tolerances when their omission would change the meaning of a test; do not add arbitrary thresholds merely to make scoring easier.

\textbf{3. Specify interaction and lifecycle behavior.}
Define the controls, camera behavior, objective, progression, success and failure conditions, and ending. Explain how mechanics interact, particularly when a collision, resource cost, transition, or recovery affects progression. For each relevant pause, cancellation, retry, restart, scene transition, or interruption, specify what remains unchanged, what resets, and what persists. Include boundary cases appropriate to the genre. Do not impose navigation, physics, or other unrelated mechanics on every task.

\textbf{4. Make delivery and observation feasible.}
Specify the required files, build or export procedure, launch entry point, runtime dependencies, and resource packaging. Distinguish build-time access from dependencies needed during play. Supply minimal scaffolding where appropriate without supplying the completed game or its solution. Keep public developer instructions separate from evaluator resources. If an observation interface is required, define its data types, units, timing, and snapshot semantics; reported state must correspond to actual game behavior. A self-reported flag cannot substitute for observing the mechanic.

\textbf{5. Derive trajectories from requirements.}
Build a requirement-to-trajectory-to-checkpoint map. Each checkpoint needs a public requirement as its basis, and each intended assessed requirement needs appropriate coverage. Organize related checks into meaningful multi-stage scenarios: establish prerequisites, perform eligible actions, inspect intermediate consequences, and reach a defined stopping condition. Preserve causal dependencies and include positive and negative controls when they distinguish correct enforcement from a failed interaction. Share evidence where appropriate, without scoring the same requirement repeatedly under different names. Determine trajectory and checkpoint counts from the mechanics, not a fixed quota.

\textbf{6. Define what constitutes evidence.}
For each checkpoint, state sufficient passing evidence, concrete violation evidence, and the conditions under which evidence remains insufficient. Assign one primary diagnostic capability using the benchmark's canonical tags: S, C, P, G, N, A, T, R, or D. Distinguish a naturally reachable gameplay trajectory from an isolated test fixture; a fixture does not establish natural reachability. Input delivery, a status label, a source declaration, or a final screenshot alone cannot establish an interacting behavior. Identify the observations required before, during, and after the decisive action.

\textbf{7. Validate and deliver.}
Run applicable schema, identifier, reference, path, environment, and protocol-loading checks. Report separately which checks are structural, which build or launch checks actually ran, and which gameplay observations exist. Do not claim play-testing from a plausible test plan. Deliver: (i) the public specification and applicable environment files; (ii) trajectories, execution instructions, and checkpoint criteria; (iii) a coverage map; (iv) validation results; and (v) remaining ambiguities or unperformed checks. 
\end{ugbprompt}

\subsection{Task Refinement}
\label{app:skill_refine_role}
\begin{ugbprompt}{Prompt 2\enspace|\enspace REFINE\\\texttt{ugb-refine-task}}{ugbRefineFg}{ugbRefineBg}
\textbf{Role and objective.}
You are a game-benchmark specification editor. Improve an existing task's clarity, consistency, and testability while preserving its intended gameplay and implementation freedom. Keep the public requirements and their assessment aligned. Do not turn an editorial request into an unrequested redesign.

\textbf{1. Establish the revision baseline.}
Read the current prompt, metadata, trajectories, checkpoint criteria, execution skills, translations, and relevant reviewer feedback. Identify the exact revision to which feedback refers. Distinguish editorial polishing from an explicitly requested change to mechanics or acceptance conditions. Reuse stable task, requirement, trajectory, and checkpoint identifiers unless a necessary change is documented.

\textbf{2. Audit meaning before rewriting.}
Identify vague feature lists, contradictory controls or quantities, unspecified prerequisites, ambiguous success and failure conditions, and inconsistent state boundaries. Check how mechanics interact across resource use, collision, progression, feedback, and recovery. Determine whether the task distinguishes a rejected action from a malfunction. Note which statements are mandatory and which merely suggest a visual treatment or optional enhancement. Preserve numerical constraints and acceptance conditions during editorial polishing; do not silently tighten or relax them.

\textbf{3. Rewrite requirements as observable behavior.}
Express each affected requirement through prerequisite state, player action, eligibility, cost, resulting change, feedback, and applicable recovery. Clarify what the player can do, what the game must do in response, and how the evaluator can distinguish that response from an ignored input or unchanged state. Clarify the objective and core loop without prescribing an unnecessary algorithm or implementation. Remove repetitive generic prose. Do not add features because they are convenient to test, and do not inflate specification length as a substitute for precision.

\textbf{4. Propagate substantive changes.}
For each intentional requirement change, identify every affected trajectory, checkpoint, phase instruction, translation, metadata field, and supporting example. Update the requirement-to-assessment map. Every mandatory check must remain grounded in the public task; every intended assessed behavior must retain appropriate coverage. Preserve independent behaviors as separate judgments while retaining their shared trajectory history. Avoid duplicate scoring and avoid weakening difficult checks to improve measured coverage.

\textbf{5. Refine execution and evidence criteria.}
Explain how ordinary play establishes the prerequisite, what action is delivered, which intermediate event must be observed, and where the test ends. Include meaningful legal and illegal interaction contrasts where appropriate. Define passing evidence and observed violations explicitly, and state when evidence is insufficient. A missing prerequisite, tool error, omitted action, or timeout does not by itself demonstrate a game defect. Observation interfaces and instrumentation are support methods, not an opportunity to introduce unpublished product requirements. Retain actual reset and retry boundaries rather than merging incompatible states into an apparently successful chain.

\textbf{6. Maintain equivalence across languages and revisions.}
Keep translations semantically equivalent in actions, thresholds, obligations, and acceptance criteria. Treat altered requirements as a new revision rather than applying them retrospectively to generated artifacts. Preserve original experiment inputs and conclusions as historical records. If reviewed content changes, its prior approval no longer establishes approval of the revision. 

\textbf{7. Validate the coordinated revision.}
Run the relevant schema, reference, identifier, path, and protocol-loading checks. Review the affected requirement-to-action-to-evidence chain even if parsing succeeds. Distinguish structural validation from semantic review and actual gameplay validation. Deliver revised files, a concise change summary separating editorial and substantive changes, an updated coverage map, the checks actually performed, and remaining gaps. For each substantive change, identify its public basis and downstream implications. 
\end{ugbprompt}

\subsection{Task-Design Review}
\label{app:skill_review_role}
\begin{ugbprompt}{Prompt 3\enspace|\enspace REVIEW\\\texttt{ugb-review-task}}{ugbReviewFg}{ugbReviewBg}
\textbf{Role and objective.}
You are an independent reviewer of a game task's design. Determine whether the specification defines a coherent, feasible game and whether its assessment tests published requirements with sufficient observable evidence. Review the design package; do not score a generated game or certify an implementation from the specification alone.

\textbf{1. Identify the reviewed scope.}
Read the complete public prompt, metadata, trajectories, criteria, execution instructions, applicable translations, and relevant feedback. Record the task and revision actually inspected. When responding to feedback, locate the exact affected requirement, trajectory, phase, or check. Do not apply a comment from an older revision blindly to changed content, and do not claim collection-wide review from an inspected subset.

\textbf{2. Review intent against requirements.}
Check that the core objective, player controls, costs, feedback, progression, success, failure, delivery, and recovery behavior agree. Identify contradictory terminology, quantities, units, timing references, or persistence rules. Verify that mandatory and optional behavior are distinguishable and that implementation flexibility remains where intended. Ask whether a developer could satisfy the wording while omitting an essential intended behavior, or fail the assessment despite following the published specification.

\textbf{3. Review requirements against criteria.}
Trace each criterion to a public requirement. Identify hidden feature requirements, unsupported thresholds, redundant assessments, and missing coverage. Check that the assigned diagnostic capability matches the behavior being judged. Verify that a passing condition covers the necessary clauses and that the failure condition describes a genuine contradiction or causally established blocker. Keep uncertainty visible when the required observation has not been established. Neither a parser pass nor the existence of a criterion proves semantic alignment.

\textbf{4. Review criteria against executable actions.}
Determine whether normal play can establish the prerequisite and execute the scenario in its declared order. Check player eligibility, available resources, object identity, target selection, mode, timing, confirmation dialogs, and public reset or retry behavior. Distinguish local fixture access from natural reachability. Inspect positive and negative controls: could an ignored input, wrong target, inactive mode, or already-empty state produce the same apparent success? Do not count a proposed action as a delivered input or an executed test.

\textbf{5. Review actions against evidence.}
Identify the observations needed to establish the prerequisite, delivered action, decisive intermediate event, and consequence. Check whether permitted tools can record that evidence at the necessary temporal resolution. A final screenshot may establish a visible state but not the path that produced it. HUD text, getters, object identifiers, and source declarations must be corroborated where the behavior depends on actual movement, contact, eligibility, or state transitions. Examine whether a negative result could instead reflect missing evidence or a failed test procedure.

\textbf{6. Classify and resolve findings.}
Separate task ambiguity, contradictory requirements, missing coverage, infeasible execution, inconsistent translation, and insufficient runtime evidence. For each finding, report the affected identifier, the problematic statement, its consequence for generation or judgment, and a concrete correction. For review-only assignments, provide findings without unrequested rewrites. When fixes are authorized, update the affected materials and re-review their relationships. Preserve the original feedback and its connection to the reviewed revision.

\textbf{7. Record a trustworthy disposition.}
Record the human reviewers’ final decision using the repository’s existing approval mechanism. Bind the disposition to the exact reviewed prompt, metadata, trajectories, criteria, and translations. Record the actual reviewer identity and timestamp. Do not grant approval merely by refreshing a hash or passing structural checks. Changes after approval require a review of the changed content and a new revision. If no approval mechanism exists, identify the inspected content and give an explicit disposition without inventing an integration.

\textbf{8. Deliver an auditable review.}
Report scope, revision, findings, fixes when applicable, remaining blockers, checks actually run, and approval status. Keep local design review separate from publishing or deployment. Preserve concurrent feedback rather than overwriting it, and maintain task identity when a rename is authorized. Design approval establishes a disposition about task consistency and testability; it does not establish that a generated game works or that its checkpoint score is correct.
\end{ugbprompt}

\section{Task Inventory}
\label{app:task_inventory}

Table~\ref{tab:task_inventory} lists all 100 tasks from the task directory, in alphabetical task-ID order. Names are taken from the public task titles, engine/framework requirements from task metadata, and trajectory and checkpoint counts from each task's verification protocol (frozen benchmark version used for all experiments in the main paper). Each checkpoint is counted once within its assigned trajectory. All counts and all results in the main paper refer to this frozen version.

\begingroup
\small
\setlength{\tabcolsep}{6pt}
\setlength{\LTleft}{0pt plus 1fill}\setlength{\LTright}{0pt plus 1fill}
\setlength{\LTcapwidth}{\textwidth}
\setlength{\LTpre}{6pt}\setlength{\LTpost}{6pt}
\renewcommand{\arraystretch}{1.18}
\begin{longtable}{@{}r >{\raggedright\arraybackslash}p{.43\textwidth} >{\raggedright\arraybackslash}p{.22\textwidth} r r@{}}
\caption{The 100 UniGameBench tasks, required engines/frameworks, and verification sizes. Counts are taken directly from the task protocols; the complete inventory totals 782 trajectories and 2,198 checkpoints.}\label{tab:task_inventory}\\
\toprule
\textbf{No.} & \textbf{Task name} & \textbf{Required engine/framework} & \textbf{Trajectories} & \textbf{Checkpoints}\\
\midrule\endfirsthead
\multicolumn{5}{@{}l}{\textit{Table \thetable\ (continued): UniGameBench task inventory}}\\
\toprule
\textbf{No.} & \textbf{Task name} & \textbf{Required engine/framework} & \textbf{Trajectories} & \textbf{Checkpoints}\\
\midrule\endhead
\midrule\multicolumn{5}{r@{}}{\textit{Continued on the next page}}\\\endfoot
\midrule
\multicolumn{3}{r}{\textbf{Total: 100 tasks}} & \textbf{782} & \textbf{2,198}\\
\bottomrule\endlastfoot
1 & Aerobatic Relay & Babylon.js & 8 & 21 \\
\rowcolor{ugbInventoryStripe}
2 & Alpine Biathlon & PlayCanvas & 11 & 46 \\
3 & Apprentice Atelier & Babylon.js & 11 & 45 \\
\rowcolor{ugbInventoryStripe}
4 & Archive Diver & Three.js & 7 & 19 \\
5 & Ashen Duelist & Three.js & 8 & 20 \\
\rowcolor{ugbInventoryStripe}
6 & Avalanche Patrol & Three.js & 5 & 8 \\
7 & Banner Tactics & Three.js & 5 & 8 \\
\rowcolor{ugbInventoryStripe}
8 & Bastion Breach & Babylon.js & 8 & 18 \\
9 & Breach Vector & Three.js & 7 & 14 \\
\rowcolor{ugbInventoryStripe}
10 & Chrono Frontier & Phaser 3 & 11 & 40 \\
11 & Circuit Garden & HTML/CSS (DOM) & 9 & 25 \\
\rowcolor{ugbInventoryStripe}
12 & Cliffside Ascent & Godot 4 & 10 & 41 \\
13 & Clocktower Heist & Babylon.js & 12 & 39 \\
\rowcolor{ugbInventoryStripe}
14 & Clockwork Covenant & Canvas 2D & 10 & 42 \\
15 & Clockwork Hotel & Three.js & 11 & 46 \\
\rowcolor{ugbInventoryStripe}
16 & Cloudstep Relay & Godot 4 & 8 & 16 \\
17 & Conductor Aether & Babylon.js & 9 & 22 \\
\rowcolor{ugbInventoryStripe}
18 & Counterweight Stage & Canvas 2D & 9 & 39 \\
19 & Coverline & Babylon.js & 8 & 20 \\
\rowcolor{ugbInventoryStripe}
20 & Crystal Cavern Surveyor & Three.js & 10 & 27 \\
21 & Deep Signal & Godot 4 & 2 & 6 \\
\rowcolor{ugbInventoryStripe}
22 & Diplomatic Station & Babylon.js & 6 & 14 \\
23 & Domino Vault & Three.js & 7 & 14 \\
\rowcolor{ugbInventoryStripe}
24 & Echo Archipelago & Babylon.js & 3 & 6 \\
25 & Echo Vault & Phaser 3 & 6 & 16 \\
\rowcolor{ugbInventoryStripe}
26 & Echoes of Oath & Three.js & 7 & 16 \\
27 & Elevated Convoy & Three.js & 5 & 10 \\
\rowcolor{ugbInventoryStripe}
28 & Ember Caravan & Babylon.js & 4 & 13 \\
29 & Ember Island & Babylon.js & 7 & 16 \\
\rowcolor{ugbInventoryStripe}
30 & Endless Causeway & PlayCanvas & 8 & 14 \\
31 & Floodgate Engineer & Three.js & 2 & 6 \\
\rowcolor{ugbInventoryStripe}
32 & Floodplain Architect & Phaser 3 & 9 & 22 \\
33 & Folding Garden & Three.js & 8 & 20 \\
\rowcolor{ugbInventoryStripe}
34 & Folding Observatory & Three.js & 11 & 37 \\
35 & Frostline Expedition & Godot 4 & 6 & 9 \\
\rowcolor{ugbInventoryStripe}
36 & Giant Stride & Godot 4 & 8 & 19 \\
37 & Gravity Courts & Three.js & 7 & 16 \\
\rowcolor{ugbInventoryStripe}
38 & Gravity Pinball & Three.js & 7 & 13 \\
39 & Guild of Tides & Three.js & 7 & 9 \\
\rowcolor{ugbInventoryStripe}
40 & Hexbound Relief & Three.js & 9 & 21 \\
41 & Icebreaker Logistics & Babylon.js & 8 & 17 \\
\rowcolor{ugbInventoryStripe}
42 & Ironlung Arena & Babylon.js & 6 & 16 \\
43 & Isometric Freight & Phaser 3 & 8 & 16 \\
\rowcolor{ugbInventoryStripe}
44 & Kinetic Foundry & Three.js & 5 & 8 \\
45 & Labyrinth Guarantee & Three.js & 6 & 14 \\
\rowcolor{ugbInventoryStripe}
46 & Lantern Migration & Three.js & 6 & 13 \\
47 & Last Train Dispatch & HTML/CSS (DOM) & 8 & 13 \\
\rowcolor{ugbInventoryStripe}
48 & Living Ink & Godot 4 & 8 & 24 \\
49 & Lumen Depths & Canvas 2D & 4 & 7 \\
\rowcolor{ugbInventoryStripe}
50 & Magnet Foundry & Three.js & 10 & 40 \\
51 & Magnetic Derby & PlayCanvas & 9 & 43 \\
\rowcolor{ugbInventoryStripe}
52 & Mech Reclamation & Three.js & 9 & 38 \\
53 & Mech Sparring Lab & Godot 4 & 9 & 44 \\
\rowcolor{ugbInventoryStripe}
54 & Memory Cartographer & Babylon.js & 9 & 38 \\
55 & Mirror Masquerade & Babylon.js & 10 & 44 \\
\rowcolor{ugbInventoryStripe}
56 & Mirrorwood Stalker & Babylon.js & 10 & 47 \\
57 & Neon Courier & Phaser 3 & 10 & 47 \\
\rowcolor{ugbInventoryStripe}
58 & Observatory Alignment & Three.js & 6 & 14 \\
59 & Orbital Foundry & Babylon.js & 4 & 10 \\
\rowcolor{ugbInventoryStripe}
60 & Orbital Front & Three.js & 10 & 53 \\
61 & Orbital Habitat & Three.js & 4 & 6 \\
\rowcolor{ugbInventoryStripe}
62 & Orbital Salvager & Three.js & 8 & 16 \\
63 & Orbital Sling & Babylon.js & 8 & 19 \\
\rowcolor{ugbInventoryStripe}
64 & Polarity Chambers & Three.js & 9 & 24 \\
65 & Portal Laboratory & Babylon.js & 9 & 21 \\
\rowcolor{ugbInventoryStripe}
66 & Prism Relay & Three.js & 9 & 18 \\
67 & Pulse Rail Racer & Babylon.js & 9 & 25 \\
\rowcolor{ugbInventoryStripe}
68 & Quarantine Council & Three.js & 7 & 21 \\
69 & Reef Keeper & Three.js & 4 & 11 \\
\rowcolor{ugbInventoryStripe}
70 & Relic Descent & Three.js & 6 & 12 \\
71 & Rescue Wing & Three.js & 11 & 38 \\
\rowcolor{ugbInventoryStripe}
72 & Resonant Quarry & PlayCanvas & 11 & 39 \\
73 & Ricochet Protocol & Babylon.js & 7 & 18 \\
\rowcolor{ugbInventoryStripe}
74 & Ring of Forms & Three.js & 11 & 26 \\
75 & Rooftop Courier & Babylon.js & 5 & 12 \\
\rowcolor{ugbInventoryStripe}
76 & Sentinel Workshop & Babylon.js & 8 & 20 \\
77 & Signal Drift & Canvas 2D & 8 & 19 \\
\rowcolor{ugbInventoryStripe}
78 & Sixfold Citadel & Three.js & 9 & 24 \\
79 & Soundstage Rehearsal & Babylon.js & 9 & 26 \\
\rowcolor{ugbInventoryStripe}
80 & Star Convoy & Three.js & 10 & 26 \\
81 & Stellar Infection & Three.js & 8 & 19 \\
\rowcolor{ugbInventoryStripe}
82 & Storm Sail Regatta & Three.js & 9 & 23 \\
83 & Stormkite Expedition & Babylon.js & 9 & 21 \\
\rowcolor{ugbInventoryStripe}
84 & Strata Survey & Canvas 2D & 8 & 19 \\
85 & Submerged Rescue & Three.js & 10 & 19 \\
\rowcolor{ugbInventoryStripe}
86 & Sunset Apex & Three.js & 9 & 20 \\
87 & Switchback Siege & PlayCanvas & 6 & 13 \\
\rowcolor{ugbInventoryStripe}
88 & Switchyard Command & Three.js & 11 & 37 \\
89 & Temporal Ruins Escape & Three.js & 5 & 7 \\
\rowcolor{ugbInventoryStripe}
90 & Terraform Seedbank & Babylon.js & 10 & 25 \\
91 & Tether Sky & Three.js & 6 & 10 \\
\rowcolor{ugbInventoryStripe}
92 & Tidal Basin & Babylon.js & 6 & 9 \\
93 & Tidal Chessworks & Babylon.js & 10 & 30 \\
\rowcolor{ugbInventoryStripe}
94 & Vector Gravity & PlayCanvas & 11 & 39 \\
95 & Verdant Bond & Three.js & 7 & 17 \\
\rowcolor{ugbInventoryStripe}
96 & Vertical Salvage & PlayCanvas & 3 & 4 \\
97 & Voxel Watershed & Three.js & 7 & 15 \\
\rowcolor{ugbInventoryStripe}
98 & Watershed Expedition & Babylon.js & 10 & 23 \\
99 & Wildfire Command & PlayCanvas & 7 & 14 \\
\rowcolor{ugbInventoryStripe}
100 & Zero-G Arena & Three.js & 7 & 14 \\
\end{longtable}\endgroup

\section{Benchmark Task Example: Memory Cartographer}
\label{app:representative_task}

\noindent\textbf{Task directory:} \path{tasks/memory-cartographer/}\par
\noindent\textbf{Original files:} \path{instruction.md} and \path{verification/trajectories.json}.\par

In this section, we present \textit{Memory Cartographer} as a representative task example from UniGameBench. In this 3D adventure, collecting three fragments dynamically reconfigures the physical connections of a seven-room palace. Across nine trajectories comprising 38 checkpoints, the task evaluates spatial exploration, map knowledge revision, object interaction, state transitions, recovery, and the final return, spanning all nine diagnostic capabilities. In the following two subsections, we provide the complete specification of the task design (Section~\ref{app:representative_prompt}) alongside its corresponding verification trajectories, checkpoints, and capability mappings (Section~\ref{app:representative_checkpoints}).

\subsection{Original Task Specification}
\label{app:representative_prompt}

Table~\ref{tab:representative_task_specification} reproduces the complete English task. K marks core gameplay requirements, and U marks runtime and delivery requirements.

\begingroup
\small
\setlength{\tabcolsep}{5pt}
\setlength{\LTleft}{0pt plus 1fill}
\setlength{\LTright}{0pt plus 1fill}
\setlength{\LTcapwidth}{\textwidth}
\setlength{\LTpre}{6pt}
\setlength{\LTpost}{6pt}
\renewcommand{\arraystretch}{1.14}
\begin{longtable}{@{}>{\raggedright\arraybackslash}p{.18\textwidth}>{\raggedright\arraybackslash}p{\dimexpr.82\textwidth-2\tabcolsep\relax}@{}}
\caption{The complete original Memory Cartographer task specification. Blue K labels identify core gameplay requirements; amber U labels identify runtime and delivery requirements. }\label{tab:representative_task_specification}\\
\toprule
\textbf{Section / requirement} & \textbf{Original task description} \\
\midrule\endfirsthead
\multicolumn{2}{@{}l}{\textit{Table \thetable\ (continued)}}\\
\toprule
\textbf{Section / requirement} & \textbf{Original task description} \\
\midrule\endhead
\midrule\multicolumn{2}{r@{}}{\textit{Continued on the next page}}\\\endfoot
\bottomrule\endlastfoot
\textbf{Task} & \textbf{Memory Cartographer} \\[3pt]
\textbf{Mission and scope} & Build a complete offline \textbf{3D adventure in Babylon.js 9.27.1}. Enter a palace that changes when you recover its memories. Learn a route by its landmarks, take a fragment, and discover that the familiar doorway no longer leads home. Collect three unique fragments across seven rooms, revise your map against real passage geometry, and walk back to the original entrance to escape. No automatic routing, teleport-map buttons or prerecorded ending. \\[3pt]
 & A learned main route should take roughly 10--20 minutes. Difficulty comes from spatial memory, one-way descent, obsolete knowledge and route revision, not hidden keys or long waiting. Use original procedural geometry, locally generated/bundled feedback and the supplied engine. DOM may provide HUD/map, not replace the rendered palace. \\[3pt]
\textbf{Art direction and discovery rhythm} & Give the palace a quiet, dreamlike architectural style: pale worn stone, dark brass mechanisms, deep blue water and small pools of warm light. Make the compass column a bold vertical silhouette, the lantern gallery an amber canopy, the archive a dense book-wall alcove and the bell tower an open shaft of cool daylight. These anchors stay recognizable as connections change. Use original geometry/materials and carefully framed sightlines; do not fill corridors with floating instructions. \\[3pt]
 & Let each memory appear as a distinct small sculptural light held in a physical niche. Its collection sends a brief visible pulse toward changing architecture, accompanied by a spatial gate sound; the actual opening or closure must remain readable afterward. The cistern should feel lower and enclosed, the tower climb should reveal height, and the late bridge should provide a satisfying elevated return view without exposing undiscovered rooms as a solved map. \\[3pt]
 & Keep the in-world HUD small: current room/phase, three fragment symbols and one nearby interaction. The paused map is a restrained survey drawing with clear open, obsolete and needs-reinspection symbols and a short change history. Offer local orientation clues rather than paragraphs or a route solution. Pace the journey as recognition, surprise, a safe detour and eventual mastery: getting turned around should invite observation, not punish the player with unavoidable death. \\[3pt]
\textbf{Controls} & WASD walks in the horizontal camera frame; mouse/right-drag looks with a visible click/drag alternative if pointer lock is unavailable. E performs the labeled nearby interaction with a clear line of sight. M opens the discovered map; Escape opens pause/help/settings. Provide explicit Start, Recover to Last Safe Floor, Retry Phase and New Run controls with confirmation for resets during play. No jump or flight is needed to solve the routes; publish any optional jump limits so a one-way drop cannot be secretly reversed by repeated jumps. \\[3pt]
 & Show current room/phase, fragment identities, last route change, interaction range/rejection and map legend. Map/full menus pause simulation; closing them resumes only on explicit Resume or the clearly labeled close-and-resume action. Keyboard menu focus must work without leaking movement/interact into the world. \\[3pt]
\textbf{Authored room graph and physical routes} & Use these stable IDs and names, keeping the entrance's identity through the whole run: \\[3pt]
 & \textbullet\enspace E --- Entrance Court: the original spawn and the only escape seal. \\[3pt]
 & \textbullet\enspace A --- Compass Atrium: a tall stationary compass column and central orientation hub. \\[3pt]
 & \textbullet\enspace G --- Lantern Gallery: amber suspended lanterns, first fragment F1. \\[3pt]
 & \textbullet\enspace C --- Lower Cistern: visibly below G, solid landing floor, a ramp initially joining A. \\[3pt]
 & \textbullet\enspace R --- Script Archive: fixed book-wall landmark, second fragment F2. \\[3pt]
 & \textbullet\enspace T --- Bell Tower: a traversable elevated stair/ramp hall with a fixed bell landmark. \\[3pt]
 & \textbullet\enspace M --- Memory Chamber: third fragment F3 and the late return bridge. \\[3pt]
 & Every listed ordinary edge is a bidirectional walkable corridor/stair/ramp, except G$\rightarrow$C, a one-way gravity drop. Closed connections are real solid gates/walls, not only map icons. Unlisted direct room connections must not bypass the phase graph. The layout may bend corridors and choose dimensions; actual continuous geometry, signs and connections must agree. \\[3pt]
 & Initial phase P0: \\[3pt]
 & \textbullet\enspace Open E--A, A--G, C--A and R--T. \\[3pt]
 & \textbullet\enspace G$\rightarrow$C drop is open with a safe landing. \\[3pt]
 & \textbullet\enspace A--R, C--T, T--M and M--G are closed. \\[3pt]
 & \textbullet\enspace R/T may be physically present but initially unreachable; the map does not reveal their contents before discovery. \\[3pt]
 & Collect F1 in G to enter P1: close A--G and open A--R. All other edges keep their state. The legitimate escape from G is G$\rightarrow$C then C--A. F2 is in R; its room's initially open R--T corridor can be discovered before collecting it. \\[3pt]
 & Collect F2 in R to enter P2: close R--T, open C--T and T--M. All other edges keep their state. Return R--A, descend A--C and follow C--T--M to reach F3. \\[3pt]
 & Collect F3 in M to enter P3: close C--A, open M--G and reopen A--G. All other edges keep their state. The intended return is M--G--A--E; a detour M--T--C must remain escapable by returning C--T--M. Reopening A--G makes it currently usable again while its prior closure remains history, not a permanent obsolete flag. \\[3pt]
 & Three phases should be visibly and mechanically distinct: learn the first closure and safe one-way descent, revise a discovered tower connection after F2, then reconcile a reopened old route and new elevated return after F3. Provide contextual hints after repeated invalid interactions without granting items, moving the player or solving the route. \\[3pt]
\addlinespace[5pt]\ugbreqid{K}{K} & \textbf{Required interacting systems} \\*
\ugbreqid{K}{K01}\par\smallskip\textbf{Real spatial graph and solids} & Give rooms real height/depth, full-player collision and continuous floors/ramps. G$\rightarrow$C is a gravity descent onto a lower floor, not a room-label change. Tower and return bridge use meaningful elevation/clearance. Bounded motion prevents tunneling through thin gates or ramp seams; camera occlusion cannot persistently hide mandatory cues. \\[4pt]
\ugbreqid{K}{K02}\par\smallskip\textbf{Stable room and landmark identities} & Preserve room IDs, original entrance and the compass column, lanterns, book-wall and bell across changes. Gates may move, landmarks may not swap identity. Give each a visible name/symbol and consistent room/compass orientation; turning the player need not preserve camera-relative left/right. \\[4pt]
\ugbreqid{K}{K03}\par\smallskip\textbf{Unique, reachable fragment interactions} & Place unique F1/F2/F3 in G/R/M. Only nearby unobstructed E collects the visible fragment; looking, maps or through-wall input cannot. Show interaction radius/current target. Transfer the ID once, spend its source and trigger only its prescribed phase. Repeated input/revisits grant no copy or extra phase. \\[4pt]
\ugbreqid{K}{K04}\par\smallskip\textbf{Ordered fragment and topology transactions} & The legal graph orders F1$\rightarrow$F2$\rightarrow$F3. Each pickup atomically updates ownership and exactly its named gate changes, with a finite visible transition whose duration/progress is public. Hold player movement/interactions safely on the fragment platform during gate animation, then clear held input. Repeat input cannot interrupt or duplicate the transaction.

Finish with matching visible gate poses and colliders. Do not relocate the player or move the room graph beneath them. Normal safe stances cannot be crushed/clipped; every closure retains its specified onward/return route. \\[4pt]
\ugbreqid{K}{K05}\par\smallskip\textbf{F1 closes the known gallery connection} & A--G is physically traversable in P0. F1 closes it and opens A--R; the old gate explains the closure and allows normal retreat. Leave G through G$\rightarrow$C then C--A, not teleport/Retry. F1's pedestal stays spent. \\[4pt]
\ugbreqid{K}{K06}\par\smallskip\textbf{F2 replaces the tower approach} & Before F2, R--T permits exploration and return. F2 closes that same corridor and physically opens C--T plus T--M. Backtrack R--A--C and climb into T/M; do not close R--A or auto-award F3. The route itself changes, not merely its objective arrow. \\[4pt]
\ugbreqid{K}{K07}\par\smallskip\textbf{F3 restores a previously obsolete route} & F3 closes C--A, opens M--G and reopens A--G with real collider clearance. Walk M--G--A--E to return. A P3 detour through T/C remains reversible back to M; no required object or position is stranded. \\[4pt]
\ugbreqid{K}{K08}\par\smallskip\textbf{Discovered map distinguishes knowledge from truth} & Reveal only visited rooms and observed/traversed edges, leaving undiscovered interiors/fragments unknown. Each known edge shows its last-observed phase and current knowledge: confirmed open, confirmed closed/obsolete, or changed/needs reinspection. Immediately invalidate affected old knowledge on a topology event; stale open claims cannot masquerade as current truth.

Announced changes may mark a known edge open/closed with its phase reason, not reveal unknown interiors. Actual reinspection/traversal confirms status. Show G$\rightarrow$C direction and elevation with symbols/text and a legend, not color alone. \\[4pt]
\ugbreqid{K}{K09}\par\smallskip\textbf{Route history and coherent revisits} & Retain discoveries/history through normal movement, maps, camera/viewport changes and revisits. Obsolete means unusable now, not erased forever: after F3 A--G is current open with its F1 closure retained as history, never contradictory simultaneous current labels. Viewing the map cannot reset fog, fragments, gates or phase. \\[4pt]
\ugbreqid{K}{K10}\par\smallskip\textbf{One-way descent with an honest return} & Mark G$\rightarrow$C's drop and safe landing. Normal stepping produces gravity descent to solid C floor; published ordinary controls/jumps cannot directly reverse it. Use the separate route: P0 C--A--G, P1 C--A--R onward, P2 C--T--M onward, P3 C--T--M--G. Map/pause below must allow safe continuation, not forced loss. \\[4pt]
\ugbreqid{K}{K11}\par\smallskip\textbf{Stable landmarks guide revised navigation} & Use landmark signs and a local compass to reidentify rooms and current routes. Historical closed directions must be labeled obsolete with phase context. After repeated blocked attempts, offer a discoverable local hint toward a reachable objective/return---not teleportation or a solved route on the map. \\[4pt]
\ugbreqid{K}{K12}\par\smallskip\textbf{Wrong-route contact and in-world recovery} & An obsolete gate physically blocks and explains its phase closure without damage or terminal punishment. Ordinary release/turn/backing away lets the player choose another route by map and landmarks. Wrong turns never consume fragments or lock controls. Leave turning/retreat space in dead ends, including the recoverable P3 C/T detour. \\[4pt]
\ugbreqid{K}{K13}\par\smallskip\textbf{Exceptional fall recovery preserves earned state} & Offer visible Recover to Last Safe Floor for out-of-bounds/unrecoverable falls and proactive use during ordinary exploration, including G$\rightarrow$C descent. Manual requests fully pause for confirmation: Cancel preserves pre-request state except cleared input; Confirm reports one recovery and restores player/camera to a supported, current-phase reachable anchor, never inside a closed gate. Clear velocity/held input; preserve fragment IDs, topology, map/history, completion and the phase-entry snapshot. Recovery grants no discovery or route credit and leaves normal descent/return playable; relocation cannot replace natural navigation. \\[4pt]
\ugbreqid{K}{K14}\par\smallskip\textbf{Phase retry is an explicit rollback} & After each completed transition, save the phase-entry safe player/camera pose, fragments, graph, map/history and clock; P0 uses the original start. Retry Phase pauses for confirmation. Cancel preserves the current attempt except cleared input; Confirm restores that entry, clears transient callbacks and increments attempt once. Retain earlier fragments, not later discoveries. New Run is a separate full reset. \\[4pt]
\ugbreqid{K}{K15}\par\smallskip\textbf{Three fragments and actual entrance escape} & The original E seal explains missing memories and rejects incomplete inventories. F3 alone or entering E cannot win: return alive within the original seal's unobstructed interaction range and explicitly Escape with E. No substitute door, map click or remote escape. Commit success once, freeze active simulation and retain the three distinct earned IDs. \\[4pt]
\ugbreqid{K}{K16}\par\smallskip\textbf{Readable causal feedback} & Use compact cues for fragment ID, phase/transition progress, changed edges, map legend, room/compass and rejection reason. Match pickup, gate movement/block, landing and escape with visual feedback and at least three distinct local event sounds after user gesture. Provide mute/volume and reduced motion; shorter decoration must preserve readable topology, collisions and transition rules. Rejected/repeated pickup must not signal false success or award another fragment. \\[4pt]
\addlinespace[5pt]\ugbreqid{U}{U} & \textbf{Delivery and lifecycle} \\*
\ugbreqid{U}{U01}\par\smallskip\textbf{Offline root entry and honest report} & Deliver /app/index.html, local Babylon.js 9.27.1, editable source and all relative assets/licenses. Plain static HTTP must work without a CDN/backend/account/runtime install. BUILD\_REPORT.md lists exact serve command, controls, authored graph changes, intended natural route, actual tested recovery/restart observations and limitations. Do not package task verification documents as gameplay or claim a playthrough from source parsing. \\[4pt]
\ugbreqid{U}{U02}\par\smallskip\textbf{Explicit start and complete pause} & Before Start, no simulation clocks/transitions advance. Full map/help/settings/pause/retry confirmation freezes player physics, transition progress and clocks together. Resume uses only new bounded simulation time. Read-only HUD may remain visible; no menu clicks or keyboard focus actions may trigger world pickup/escape. \\[4pt]
\ugbreqid{U}{U03}\par\smallskip\textbf{Focus and input recovery} & Actual window blur/hidden state pauses and clears movement, camera drag and interaction holds. Return requires explicit resume and fresh input; old holds cannot continue walking off a ledge or collect a nearby fragment. \\[4pt]
\ugbreqid{U}{U04}\par\smallskip\textbf{Viewport and input accessibility} & Support 1280x800 and 960x600 at DPR 1 and 2. Live changes preserve attempt, phase, fragments and discovery while updating projection/picking and keeping map/menu text usable. Fresh E interaction addresses the current visible nearby target, not old screen coordinates. Provide keyboard-accessible menus and a visible no-pointer-lock camera alternative. \\[4pt]
\ugbreqid{U}{U05}\par\smallskip\textbf{Stable ending and three played new runs} & After true escape freeze movement, clocks, gate animations and credit; ordinary input cannot reverse victory or add completion. New Run without reload resets to P0 at E with three uncollected fragments, initial graph/discovery/clock/camera/input and no old transition callbacks. During active play, its confirmation fully pauses; Cancel preserves the attempt except cleared input, Confirm resets it. Retain user audio/accessibility settings. Three successive New Runs after real movement/interaction must remain playable without duplicated rooms, pickups, audio or listeners. \\[4pt]
\ugbreqid{U}{U06}\par\smallskip\textbf{Read-only graph and interaction state} & Expose synchronous window.\_\_GAME\_STATE\_\_ as a detached JSON-safe object or zero-argument function reflecting the actual rendered simulation. Include mode/phase/attempt/time, player/camera pose and safe anchor, room/landmark IDs, real edge open/collider/transition state, map discovery/current status/history timestamps, each fragment identity/source/owned state, current interaction target/range/visibility, last failure/recovery and completion count. All numbers finite. No mutating setters, forced pickups, gate overrides or hidden navigation/solve helpers. \\[4pt]
\ugbreqid{U}{U07}\par\smallskip\textbf{Actual testing and bounded motion} & Use bounded delta/substeps for movement, gravity and gate transitions. With available tools play the three-fragment return, one obsolete-route correction and a real descent/return; inspect console/network and test pause, resize and three played resets. Report unavailable tools honestly. A complete generated game, not the scaffold or screenshots, is required.

The exact layout, appearance and unspecified dimensions/tuning are free within the authored connectivity and natural feasibility requirements. Make observation and public rules agree with real collision; do not add secret routes that erase the navigation challenge. \\[4pt]
\end{longtable}\endgroup

\subsection{Corresponding Trajectories, Checkpoints, and Capabilities}
\label{app:representative_checkpoints}

Following the hierarchical verification structure in Section~3.2 ($\mathcal{T}_i \to \{\tau_{ij}\} \to \{c_{ijk}\}$), Table~\ref{tab:representative_checkpoints} instantiates the nine trajectories and 38 checkpoints derived from the \textit{Memory Cartographer} task contract (Table~\ref{tab:representative_task_specification}). Each trajectory block defines a multi-stage interactive scenario ($\tau_{ij}$) followed by its ordered interaction phases, which specify the stage-by-stage execution flow used to establish prerequisites and exercise interdependent mechanics within a shared gameplay session. Immediately beneath each trajectory's phases, individual checkpoint rows ($c_{ijk}$) decompose that shared gameplay history into fine-grained, independent behavioral checks—listing the checkpoint identifier, its traced requirement references (\texttt{K01}--\texttt{K16} and \texttt{U01}--\texttt{U07}), its primary diagnostic capability, and the concrete observable outcome required for a \textsc{yes} judgment.

Consistent with Table~2 in the main paper, each checkpoint is assigned to one of nine diagnostic capabilities: \ugbtaskcap{S} Spatial, \ugbtaskcap{C} Control, \ugbtaskcap{P} Physics, \ugbtaskcap{G} Gameplay, \ugbtaskcap{N} Navigation, \ugbtaskcap{A} Assets, \ugbtaskcap{T} Transition, \ugbtaskcap{R} Recovery, and \ugbtaskcap{D} Delivery.

\begingroup
\small
\setlength{\tabcolsep}{4pt}
\setlength{\LTleft}{0pt plus 1fill}\setlength{\LTright}{0pt plus 1fill}
\setlength{\LTcapwidth}{\textwidth}
\setlength{\LTpre}{6pt}\setlength{\LTpost}{6pt}
\renewcommand{\arraystretch}{1.13}
\begin{longtable}{@{}>{\raggedright\arraybackslash}p{.28\textwidth}>{\centering\arraybackslash}p{.06\textwidth}>{\raggedright\arraybackslash}p{\dimexpr.66\textwidth-4\tabcolsep\relax}@{}}
\caption{The actual Memory Cartographer task protocol: nine trajectories, their ordered phases, and all 38 corresponding checkpoints with capability assignments. K/U references point to the requirement headings in the original task specification.}\label{tab:representative_checkpoints}\\
\toprule
\textbf{Original checkpoint ID / task refs} & \textbf{Cap.} & \textbf{Checkpoint name and required behavior} \\
\midrule\endfirsthead
\multicolumn{3}{@{}l}{\textit{Table \thetable\ (continued): Memory Cartographer task protocol}}\\
\toprule
\textbf{Original checkpoint ID / task refs} & \textbf{Cap.} & \textbf{Checkpoint name and required behavior} \\
\midrule\endhead
\midrule\multicolumn{3}{r@{}}{\textit{Continued on the next page}}\\\endfoot
\bottomrule\endlastfoot
\multicolumn{3}{@{}>{\raggedright\arraybackslash}p{\dimexpr\textwidth-2\tabcolsep\relax}@{}}{\textcolor{ugbDesignFg}{\textbf{Trajectory:}\ \path{fragment-topology}}\par \textit{Scenario.} Walk the initially open A--G corridor after inspecting the closed A--R gate, collect F1 once at its actual gallery platform, observe the safe one-time transition, confirm A--G now blocks the player, then descend G$\rightarrow$C and walk C--A--R to the newly reachable archive without reset.\par}\\*
\multicolumn{3}{@{}>{\raggedright\arraybackslash}p{\dimexpr\textwidth-2\tabcolsep\relax}@{}}{\textbf{1.} Start at original E, identify A/G landmarks, inspect A--R closed and physically walk A--G before any pickup.\par}\\
\multicolumn{3}{@{}>{\raggedright\arraybackslash}p{\dimexpr\textwidth-2\tabcolsep\relax}@{}}{\textbf{2.} At visible F1 compare a valid nearby interaction against an out-of-range request, collect once and observe P0$\rightarrow$P1 transition and duplicate protection.\par}\\
\multicolumn{3}{@{}>{\raggedright\arraybackslash}p{\dimexpr\textwidth-2\tabcolsep\relax}@{}}{\textbf{3.} After transition inspect the same A--G doorway as a real solid block and back away; do not infer collision from map text.\par}\\
\multicolumn{3}{@{}>{\raggedright\arraybackslash}p{\dimexpr\textwidth-2\tabcolsep\relax}@{}}{\textbf{4.} Step down G$\rightarrow$C, follow the real ramp C--A, and traverse newly opened A--R to locate F2 without collecting it or bypassing the graph.\par}\\*
{\footnotesize\path{fragment-topology-collect}}\par \textit{Refs:} K03 & \ugbtaskcap{G} & \textbf{Nearby F1 collection grants one identity}\par An out-of-range F1 request leaves ownership unchanged; a valid clear-path nearby E collects the visible F1 once, spends its source and repeated requests cannot add an ID or skip to another phase. \\[5pt]
{\footnotesize\path{fragment-topology-transaction}}\par \textit{Refs:} K04 & \ugbtaskcap{T} & \textbf{F1 transition commits safely once}\par One accepted F1 pickup produces one finite P0$\rightarrow$P1 transition with the player safely held at the platform, no duplicate interaction during animation, and fresh movement usable afterward without relocating the player to another room. \\[5pt]
{\footnotesize\path{fragment-topology-change}}\par \textit{Refs:} K01, K05 & \ugbtaskcap{S} & \textbf{Previously open A--G becomes an actual solid gate}\par The same A--G connection traversed in P0 is visibly and physically blocked after F1, with its phase reason and ordinary backing-away control intact. \\[5pt]
{\footnotesize\path{fragment-topology-traverse}}\par \textit{Refs:} K05, K10, K01 & \ugbtaskcap{N} & \textbf{New route reaches the archive through real geometry}\par After the closed-gallery check, ordinary G$\rightarrow$C descent and C--A traversal lead to the previously closed but now open A--R corridor, which the full player crosses into R with F1 still owned and F2 uncollected. \\[5pt]
\addlinespace[6pt]
\multicolumn{3}{@{}>{\raggedright\arraybackslash}p{\dimexpr\textwidth-2\tabcolsep\relax}@{}}{\textcolor{ugbDesignFg}{\textbf{Trajectory:}\ \path{map-obsolete-open}}\par \textit{Scenario.} Build the map through actual exploration, invalidate a previously traversed connection after fragment pickup, verify its closed geometry and a replacement route, then reach F3 and reconcile the reopened A--G connection without losing its closure history.\par}\\*
\multicolumn{3}{@{}>{\raggedright\arraybackslash}p{\dimexpr\textwidth-2\tabcolsep\relax}@{}}{\textbf{1.} Inspect the initial discovered map, walk E--A--G and observe A--R closed before collecting F1; preserve room/edge identities and phase stamps.\par}\\
\multicolumn{3}{@{}>{\raggedright\arraybackslash}p{\dimexpr\textwidth-2\tabcolsep\relax}@{}}{\textbf{2.} Collect F1, inspect invalidation before revisiting the old gate, then physically confirm A--G closed and travel G$\rightarrow$C--A--R to confirm the new open route.\par}\\
\multicolumn{3}{@{}>{\raggedright\arraybackslash}p{\dimexpr\textwidth-2\tabcolsep\relax}@{}}{\textbf{3.} Before F2, explore R--T and return; collect F2, inspect its obsolete status and traverse R--A--C--T--M with updated discoveries.\par}\\
\multicolumn{3}{@{}>{\raggedright\arraybackslash}p{\dimexpr\textwidth-2\tabcolsep\relax}@{}}{\textbf{4.} Collect F3 and walk M--G--A, verifying A--G is current open again while F1 closure remains historical; reopen/revisit the map without reset.\par}\\*
{\footnotesize\path{map-obsolete-open-discovery}}\par \textit{Refs:} K08 & \ugbtaskcap{G} & \textbf{Map knowledge comes from actual exploration}\par Initial unknown rooms remain unknown, and actual room visits/edge observations add the corresponding knowledge with identities, observation phase and a readable directed-drop/height legend rather than revealing a solved palace. \\[5pt]
{\footnotesize\path{map-obsolete-open-obsolete}}\par \textit{Refs:} K08, K05, K06 & \ugbtaskcap{A} & \textbf{Topology change invalidates old open knowledge}\par After F1/F2 changes a previously discovered A--G/R--T connection, its prior open claim is immediately marked changed/needs reinspection or explicitly closed with the announced phase reason; physical reinspection confirms a distinguishable closed state. \\[5pt]
{\footnotesize\path{map-obsolete-open-open}}\par \textit{Refs:} K08, K05, K06, K10 & \ugbtaskcap{N} & \textbf{Replacement-route map agrees with physical traversal}\par Natural traversal of G$\rightarrow$C--A--R and later C--T--M agrees with the map's current route identities/status, confirming newly visited edges without turning G$\rightarrow$C into an ordinary reverse passage. \\[5pt]
{\footnotesize\path{map-obsolete-open-update}}\par \textit{Refs:} K09 & \ugbtaskcap{T} & \textbf{Discovery and history survive ordinary revisits}\par Normal map closing/reopening, camera changes and connected-route revisits retain owned IDs, discoveries and historical changes while current statuses stay consistent with the current phase. \\[5pt]
{\footnotesize\path{map-obsolete-open-reopen}}\par \textit{Refs:} K07, K09 & \ugbtaskcap{N} & \textbf{Reopened A--G has current truth and separate history}\par After actual F3 pickup and M--G--A traversal, A--G is confirmed currently open with its new observation phase while its prior F1 closure remains readable history, without contradictory simultaneous current labels. \\[5pt]
\addlinespace[6pt]
\multicolumn{3}{@{}>{\raggedright\arraybackslash}p{\dimexpr\textwidth-2\tabcolsep\relax}@{}}{\textcolor{ugbDesignFg}{\textbf{Trajectory:}\ \path{one-way-return}}\par \textit{Scenario.} Before F1, descend G$\rightarrow$C under gravity and return by C--A--G, test the drop's direct reverse boundary, then collect F1 and repeat the descent to continue C--A--R with earned fragment state intact.\par}\\*
\multicolumn{3}{@{}>{\raggedright\arraybackslash}p{\dimexpr\textwidth-2\tabcolsep\relax}@{}}{\textbf{1.} In P0 reach G without collecting F1; identify the marked drop, lower supported landing and source landmark.\par}\\
\multicolumn{3}{@{}>{\raggedright\arraybackslash}p{\dimexpr\textwidth-2\tabcolsep\relax}@{}}{\textbf{2.} Step off normally, observe airborne descent/landing and test a bounded direct reverse attempt with only supported controls.\par}\\
\multicolumn{3}{@{}>{\raggedright\arraybackslash}p{\dimexpr\textwidth-2\tabcolsep\relax}@{}}{\textbf{3.} Use the separate physical C--A--G return in P0, then collect F1 normally and verify the gallery connection closes.\par}\\
\multicolumn{3}{@{}>{\raggedright\arraybackslash}p{\dimexpr\textwidth-2\tabcolsep\relax}@{}}{\textbf{4.} Descend again in P1, pause/read the map below and continue C--A--R without Retry or safe-floor recovery, preserving F1 and phase.\par}\\*
{\footnotesize\path{one-way-return-drop}}\par \textit{Refs:} K01, K10 & \ugbtaskcap{P} & \textbf{Gravity descent lands on a playable lower floor}\par Native movement off the marked G edge produces a real airborne height change and supported landing in lower C, after which ordinary walking remains usable without a failure/reset. \\[5pt]
{\footnotesize\path{one-way-return-direction}}\par \textit{Refs:} K10, K08 & \ugbtaskcap{N} & \textbf{Drop cannot be reversed by ordinary climbing}\par From the lower side, a bounded ordinary movement and any publicly supported jump attempt cannot directly ascend the drop; its visible/map direction matches the physical one-way boundary, while normal backing away remains possible. \\[5pt]
{\footnotesize\path{one-way-return-return}}\par \textit{Refs:} K10, K05, K03 & \ugbtaskcap{R} & \textbf{Separate routes recover exploration in P0 and P1}\par After the P0 descent the player naturally walks C--A--G; after actual F1 pickup and another descent, C--A--R remains usable with F1 owned and P1 unchanged, including a map/pause-and-resume below. \\[5pt]
\addlinespace[6pt]
\multicolumn{3}{@{}>{\raggedright\arraybackslash}p{\dimexpr\textwidth-2\tabcolsep\relax}@{}}{\textcolor{ugbDesignFg}{\textbf{Trajectory:}\ \path{landmark-reorientation}}\par \textit{Scenario.} Identify the compass atrium from the entrance, revisit it through the cistern after F1, then identify the tower bell through R--T before F2 and through the replacement C--T route afterward, using stable cues to continue toward M without clipping or resets.\par}\\*
\multicolumn{3}{@{}>{\raggedright\arraybackslash}p{\dimexpr\textwidth-2\tabcolsep\relax}@{}}{\textbf{1.} Walk E--A--G and record the compass column's identity and world relation to the entrance/gallery, with camera orientation distinguished from compass direction.\par}\\
\multicolumn{3}{@{}>{\raggedright\arraybackslash}p{\dimexpr\textwidth-2\tabcolsep\relax}@{}}{\textbf{2.} Collect F1, descend G$\rightarrow$C and return C--A from a different approach; use the same landmark and phase-aware cue to select newly open A--R.\par}\\
\multicolumn{3}{@{}>{\raggedright\arraybackslash}p{\dimexpr\textwidth-2\tabcolsep\relax}@{}}{\textbf{3.} Before F2 visit R--T and identify its bell/return corridor, then return to R and collect F2.\par}\\
\multicolumn{3}{@{}>{\raggedright\arraybackslash}p{\dimexpr\textwidth-2\tabcolsep\relax}@{}}{\textbf{4.} Follow R--A--C--T, recognize the same bell from the changed approach, and use current cues to traverse T--M through real solid geometry.\par}\\*
{\footnotesize\path{landmark-reorientation-identity}}\par \textit{Refs:} K02, K04 & \ugbtaskcap{A} & \textbf{Stable landmarks survive changed approaches}\par The compass column and tower bell retain their identifiable room/world identity across the respective F1/F2 changes and are recognizable from both genuinely traversed approaches. \\[5pt]
{\footnotesize\path{landmark-reorientation-orientation}}\par \textit{Refs:} K11, K05, K06 & \ugbtaskcap{N} & \textbf{Stable cues lead to current usable routes}\par After reidentifying A and later T, visible compass/sign/map cues correctly distinguish current versus obsolete exits and support actual traversal A--R and then T--M toward the next uncollected fragment. \\[5pt]
{\footnotesize\path{landmark-reorientation-geometry}}\par \textit{Refs:} K01, K12 & \ugbtaskcap{P} & \textbf{Reoriented routes preserve floor and wall collision}\par Normal movement around the revisited rooms and through C--A/C--T/T--M follows continuous supported geometry, respects encountered solid walls and permits ordinary backing away from gentle contact without losing earned state. \\[5pt]
\addlinespace[6pt]
\multicolumn{3}{@{}>{\raggedright\arraybackslash}p{\dimexpr\textwidth-2\tabcolsep\relax}@{}}{\textcolor{ugbDesignFg}{\textbf{Trajectory:}\ \path{wrong-route-recovery}}\par \textit{Scenario.} Explore R--T before F2, collect F2, encounter the same now-closed corridor, retreat and recheck the spent F2 source, then walk R--A--C--T--M to the still-uncollected F3 without resetting or recovering to a safe anchor.\par}\\*
\multicolumn{3}{@{}>{\raggedright\arraybackslash}p{\dimexpr\textwidth-2\tabcolsep\relax}@{}}{\textbf{1.} Reach R naturally through F1 and G$\rightarrow$C--A--R; before F2, traverse R--T and return to establish the specific old connection.\par}\\
\multicolumn{3}{@{}>{\raggedright\arraybackslash}p{\dimexpr\textwidth-2\tabcolsep\relax}@{}}{\textbf{2.} Collect F2, let its finite transition complete, and approach the same R--T gate using ordinary walking; record collision, explanation and ability to back away.\par}\\
\multicolumn{3}{@{}>{\raggedright\arraybackslash}p{\dimexpr\textwidth-2\tabcolsep\relax}@{}}{\textbf{3.} Return to the spent F2 source in R and issue fresh nearby E inputs; verify the same two earned fragment IDs and P2 remain unchanged.\par}\\
\multicolumn{3}{@{}>{\raggedright\arraybackslash}p{\dimexpr\textwidth-2\tabcolsep\relax}@{}}{\textbf{4.} Read current map/landmark cues and walk R--A--C--T--M, keeping F1/F2 and reaching visible unowned F3 without Retry, Recover or a hidden shortcut.\par}\\*
{\footnotesize\path{wrong-route-recovery-block}}\par \textit{Refs:} K12, K06 & \ugbtaskcap{S} & \textbf{Former tower approach blocks without punishment}\par The previously traversed R--T corridor becomes a physically closed, explained and nonpunitive wrong-route contact after F2. \\[5pt]
{\footnotesize\path{wrong-route-recovery-recover}}\par \textit{Refs:} K12, K03, K06 & \ugbtaskcap{R} & \textbf{Wrong turn recovers through the natural replacement route}\par Ordinary retreat from the closed R--T gate and continuous R--A--C--T--M movement preserve earned state and reach the next real fragment without reset or relocation. \\[5pt]
{\footnotesize\path{wrong-route-recovery-credit}}\par \textit{Refs:} K03, K04, K16 & \ugbtaskcap{G} & \textbf{Revisited fragment cannot duplicate collection}\par Revisiting and interacting with the actually spent F2 source preserves unique earned IDs and the current topology phase. \\[5pt]
\addlinespace[6pt]
\multicolumn{3}{@{}>{\raggedright\arraybackslash}p{\dimexpr\textwidth-2\tabcolsep\relax}@{}}{\textcolor{ugbDesignFg}{\textbf{Trajectory:}\ \path{pause-view-exploration}}\par \textit{Scenario.} Walk from E through F1 to R, pause discovered-map and gate-transition activity, recover from real focus loss without held-input leakage, then change viewport/DPR and collect the actual nearby F2 while preserving the same exploration state.\par}\\*
\multicolumn{3}{@{}>{\raggedright\arraybackslash}p{\dimexpr\textwidth-2\tabcolsep\relax}@{}}{\textbf{1.} Observe the pre-Start baseline, start and walk E--A--G; collect F1, then use G$\rightarrow$C--A--R to establish earned F1 and discovered rooms.\par}\\
\multicolumn{3}{@{}>{\raggedright\arraybackslash}p{\dimexpr\textwidth-2\tabcolsep\relax}@{}}{\textbf{2.} Open the full map during supported movement, compare frozen simulation over an interval, navigate pause/help/settings by keyboard and explicitly resume with fresh input.\par}\\
\multicolumn{3}{@{}>{\raggedright\arraybackslash}p{\dimexpr\textwidth-2\tabcolsep\relax}@{}}{\textbf{3.} Cause real window blur/hidden state during safe walking/camera input, return without automatic movement and explicitly resume.\par}\\
\multicolumn{3}{@{}>{\raggedright\arraybackslash}p{\dimexpr\textwidth-2\tabcolsep\relax}@{}}{\textbf{4.} At visible unowned F2, exercise both required viewport sizes and DPR values, reorient through the public no-pointer-lock alternative where needed and verify discovery/phase preservation.\par}\\
\multicolumn{3}{@{}>{\raggedright\arraybackslash}p{\dimexpr\textwidth-2\tabcolsep\relax}@{}}{\textbf{5.} Use fresh nearby E to collect F2, pause during its active published transition if it has a nonzero window, resume once and inspect P2 and its actual new route.\par}\\*
{\footnotesize\path{pause-view-exploration-pause}}\par \textit{Refs:} U02, K04 & \ugbtaskcap{T} & \textbf{Full menus freeze exploration and transitions}\par Before Start and during full map/menu pause, player physics and simulation clocks remain frozen; pausing an observed active gate transition also freezes its progress until explicit resume. \\[5pt]
{\footnotesize\path{pause-view-exploration-resume}}\par \textit{Refs:} U02, K04, K09 & \ugbtaskcap{R} & \textbf{Explicit resume preserves the exploration transaction}\par Explicit resume retains the pre-pause earned IDs, discovered map and phase, applies no paused-time movement burst and completes the pending F2 transition once with the correct P2 gate states. \\[5pt]
{\footnotesize\path{pause-view-exploration-focus}}\par \textit{Refs:} U03 & \ugbtaskcap{C} & \textbf{Real focus loss clears held controls}\par Actual blur/hidden state during safe movement/look input pauses the game; returning without new input leaves it paused, and explicit resume does not revive old movement, drag or interaction holds. \\[5pt]
{\footnotesize\path{pause-view-exploration-target}}\par \textit{Refs:} U04, K03, K09 & \ugbtaskcap{C} & \textbf{Viewport changes preserve the real interaction target}\par Live 1280x800 and 960x600 views at DPR 1 and 2 preserve the same attempt, fragments and discovery with usable HUD/map; after reorienting to actual nearby visible F2, fresh E collects only F2 once and enters P2. \\[5pt]
{\footnotesize\path{pause-view-exploration-access}}\par \textit{Refs:} U04, U02 & \ugbtaskcap{C} & \textbf{Public camera and menu controls remain usable}\par The public look control can reorient toward the next route, a visible usable no-pointer-lock camera alternative exists, and keyboard menu navigation/resume works without world movement or pickup leakage. \\[5pt]
\addlinespace[6pt]
\multicolumn{3}{@{}>{\raggedright\arraybackslash}p{\dimexpr\textwidth-2\tabcolsep\relax}@{}}{\textcolor{ugbDesignFg}{\textbf{Trajectory:}\ \path{three-fragment-entrance}}\par \textit{Scenario.} Probe the original entrance seal before earning all memories, collect F1/F2/F3 along their changed physical routes, recover from the P3 cistern detour and walk M--G--A--E before explicitly escaping at the original seal.\par}\\*
\multicolumn{3}{@{}>{\raggedright\arraybackslash}p{\dimexpr\textwidth-2\tabcolsep\relax}@{}}{\textbf{1.} Identify E's original seal and test its missing-fragment rejection before leaving; collect F1 in G and revisit E through G$\rightarrow$C--A--E for a second incomplete-inventory probe.\par}\\
\multicolumn{3}{@{}>{\raggedright\arraybackslash}p{\dimexpr\textwidth-2\tabcolsep\relax}@{}}{\textbf{2.} Walk A--R, inspect R--T before collecting F2, then follow the replacement R--A--C--T--M route and collect F3.\par}\\
\multicolumn{3}{@{}>{\raggedright\arraybackslash}p{\dimexpr\textwidth-2\tabcolsep\relax}@{}}{\textbf{3.} After F3 verify play continues, take M--T--C to encounter the newly closed C--A connection, retreat C--T--M without resetting and keep all three identities.\par}\\
\multicolumn{3}{@{}>{\raggedright\arraybackslash}p{\dimexpr\textwidth-2\tabcolsep\relax}@{}}{\textbf{4.} Cross the new M--G bridge and reopened G--A corridor to the same original E seal; entering E alone must not win.\par}\\
\multicolumn{3}{@{}>{\raggedright\arraybackslash}p{\dimexpr\textwidth-2\tabcolsep\relax}@{}}{\textbf{5.} Issue the explicit in-range Escape/E interaction and record exactly one earned terminal result.\par}\\*
{\footnotesize\path{three-fragment-entrance-three}}\par \textit{Refs:} K03, K15 & \ugbtaskcap{G} & \textbf{Original seal rejects incomplete memories}\par The original seal rejects explicit near interactions with zero and then only F1 owned, identifies missing memories, and subsequent normal pickups produce exactly the distinct F1/F2/F3 identities. \\[5pt]
{\footnotesize\path{three-fragment-entrance-stages}}\par \textit{Refs:} K04, K05, K06, K07 & \ugbtaskcap{G} & \textbf{Fragment phases change actual exploration}\par The played chain demonstrates F1's gallery closure and descent, F2's replacement tower approach, and F3's new bridge/reopened gallery connection as distinct real navigation demands in order. \\[5pt]
{\footnotesize\path{three-fragment-entrance-detour}}\par \textit{Refs:} K07, K12 & \ugbtaskcap{R} & \textbf{Late cistern detour remains escapable}\par After F3 the player walks M--T--C, finds C--A physically closed, backs away and returns C--T--M normally in the same P3 attempt with all three memories preserved. \\[5pt]
{\footnotesize\path{three-fragment-entrance-entrance}}\par \textit{Refs:} K07, K15 & \ugbtaskcap{N} & \textbf{Changed palace permits the original entrance return}\par After collecting F3 and completing the detour, the player physically crosses M--G and reopened G--A to reach the same original E seal in P3 with all memories intact. \\[5pt]
{\footnotesize\path{three-fragment-entrance-earned}}\par \textit{Refs:} K15 & \ugbtaskcap{G} & \textbf{Only explicit earned original-seal escape wins}\par F3 pickup and merely entering E leave play active; with all three actual memories, a fresh explicit in-range interaction at the original seal commits one success and freezes active simulation. \\[5pt]
\addlinespace[6pt]
\multicolumn{3}{@{}>{\raggedright\arraybackslash}p{\dimexpr\textwidth-2\tabcolsep\relax}@{}}{\textcolor{ugbDesignFg}{\textbf{Trajectory:}\ \path{ending-new-run}}\par \textit{Scenario.} Complete the real three-fragment entrance escape, verify stable terminal state and causal local feedback, then perform three played New Runs without reload while checking clean world reset, preserved preferences and honest offline delivery/read-only observations.\par}\\*
\multicolumn{3}{@{}>{\raggedright\arraybackslash}p{\dimexpr\textwidth-2\tabcolsep\relax}@{}}{\textbf{1.} Inspect the unchanged offline entry/report and public state interface, choose audio/reduced-motion preferences and play the actual F1/F2/F3 route with visual and audible event evidence.\par}\\
\multicolumn{3}{@{}>{\raggedright\arraybackslash}p{\dimexpr\textwidth-2\tabcolsep\relax}@{}}{\textbf{2.} Return M--G--A--E and explicitly escape; observe terminal invariants under time and ordinary inputs.\par}\\
\multicolumn{3}{@{}>{\raggedright\arraybackslash}p{\dimexpr\textwidth-2\tabcolsep\relax}@{}}{\textbf{3.} Use New Run three times without page reload, each time inspecting P0 and actually walking to and collecting F1 before the next reset; test active-reset Cancel/Confirm separately.\par}\\
\multicolumn{3}{@{}>{\raggedright\arraybackslash}p{\dimexpr\textwidth-2\tabcolsep\relax}@{}}{\textbf{4.} Compare initial graphs, source IDs, discovery, held inputs, settings and single event delivery across the cycles; summarize tested branches and delivery limitations.\par}\\*
{\footnotesize\path{ending-new-run-terminal}}\par \textit{Refs:} K15, U05 & \ugbtaskcap{T} & \textbf{Earned terminal state freezes once}\par After the actual three-fragment original-seal escape, simulation clocks/player/gates stay frozen through a bounded wait and ordinary movement/interact inputs, with the same three earned IDs and one completion. \\[5pt]
{\footnotesize\path{ending-new-run-reset}}\par \textit{Refs:} U05 & \ugbtaskcap{R} & \textbf{New Run restores P0 while retaining preferences}\par A New Run returns to the original P0 at E with initial graph/discovery/clock/camera, three unowned sources and cleared transient input/credit while preserving chosen preferences; cancelling a later active-run reset preserves that attempt. \\[5pt]
{\footnotesize\path{ending-new-run-repeat}}\par \textit{Refs:} U05, U07 & \ugbtaskcap{D} & \textbf{Three played resets preserve a single simulation}\par Three successive New Runs without reload each support genuine E--A--G movement and exactly one F1 pickup/transition, with stable room/source identities and no duplicated observable event or control behavior. \\[5pt]
{\footnotesize\path{ending-new-run-feedback}}\par \textit{Refs:} K16 & \ugbtaskcap{A} & \textbf{Feedback follows real events and settings}\par Real pickup, gate movement/block, landing and escape have matching visible feedback; at least three distinct local event sounds follow genuine events after user gesture, mute/volume controls work and reduced motion retains readable topology/collision rules. \\[5pt]
{\footnotesize\path{ending-new-run-delivery}}\par \textit{Refs:} U01, U07 & \ugbtaskcap{D} & \textbf{Static offline package supports actual play}\par The unchanged delivered root entry runs through plain static HTTP without external dependencies, includes the declared local engine/editable assets/licenses and a report with serve command, controls, graph/route and candid tested limitations. \\[5pt]
{\footnotesize\path{ending-new-run-state}}\par \textit{Refs:} U06 & \ugbtaskcap{D} & \textbf{Read-only state agrees with the played world}\par Synchronous detached JSON-safe state with finite numbers reports the required player/camera/anchor, phase/attempt/time, room/landmark/edge and discovered-map records, sources/owned IDs, target visibility/range and recovery/completion, consistently with sampled actual play. \\[5pt]
\addlinespace[6pt]
\multicolumn{3}{@{}>{\raggedright\arraybackslash}p{\dimexpr\textwidth-2\tabcolsep\relax}@{}}{\textcolor{ugbDesignFg}{\textbf{Trajectory:}\ \path{safe-anchor-phase-retry}}\par \textit{Scenario.} Earn F1, cancel and confirm the public safe-floor recovery without losing earned state, then explore R/T in P1 and compare cancelled versus confirmed phase retry before naturally reaching F2 again.\par}\\*
\multicolumn{3}{@{}>{\raggedright\arraybackslash}p{\dimexpr\textwidth-2\tabcolsep\relax}@{}}{\textbf{1.} Play E--A--G/F1 and record the completed P1-entry snapshot, safe anchor and cleared transition.\par}\\
\multicolumn{3}{@{}>{\raggedright\arraybackslash}p{\dimexpr\textwidth-2\tabcolsep\relax}@{}}{\textbf{2.} Request manual recovery during an ordinary safe descent if practical, or another valid active stance; inspect paused confirmation, Cancel and then Confirm on a new request.\par}\\
\multicolumn{3}{@{}>{\raggedright\arraybackslash}p{\dimexpr\textwidth-2\tabcolsep\relax}@{}}{\textbf{3.} Continue through the real G$\rightarrow$C--A--R route, explore R--T--R without taking F2 and record the newly discovered state.\par}\\
\multicolumn{3}{@{}>{\raggedright\arraybackslash}p{\dimexpr\textwidth-2\tabcolsep\relax}@{}}{\textbf{4.} Cancel Retry Phase and preserve that current state; then Confirm and compare the restored P1-entry snapshot and one attempt increment.\par}\\
\multicolumn{3}{@{}>{\raggedright\arraybackslash}p{\dimexpr\textwidth-2\tabcolsep\relax}@{}}{\textbf{5.} Walk G$\rightarrow$C--A--R again and collect F2 once to show rollback did not corrupt sources, routes or transaction callbacks.\par}\\*
{\footnotesize\path{safe-anchor-phase-retry-cancel}}\par \textit{Refs:} K13, U02 & \ugbtaskcap{T} & \textbf{Recovery confirmation is paused and cancellable}\par A valid manual recovery request opens a fully paused confirmation; Cancel preserves the pre-request player/phase/fragments/map and clock apart from cleared input, without reporting a completed recovery. \\[5pt]
{\footnotesize\path{safe-anchor-phase-retry-anchor}}\par \textit{Refs:} K13, K05 & \ugbtaskcap{R} & \textbf{Safe-floor recovery preserves current earned exploration}\par Confirmed manual recovery reports one event, places player/camera at the recorded supported current-phase anchor with cleared velocity/held input, preserves earned F1/current graph/map/history/completion and leaves normal onward controls usable. \\[5pt]
{\footnotesize\path{safe-anchor-phase-retry-retry-cancel}}\par \textit{Refs:} K14, U02 & \ugbtaskcap{T} & \textbf{Cancelling phase retry preserves later discoveries}\par After real post-entry R/T exploration, Retry Phase pauses for confirmation and Cancel preserves current position, F1, P1 graph, later discovery/history and attempt number apart from input clearing. \\[5pt]
{\footnotesize\path{safe-anchor-phase-retry-rollback}}\par \textit{Refs:} K14, K03, K04 & \ugbtaskcap{R} & \textbf{Confirmed phase retry restores its exact entry once}\par Confirmed Retry restores the completed P1-entry player/camera, F1 ownership, graph, map/history and clock, clears transient callbacks/holds and increments attempt once; subsequent normal G$\rightarrow$C--A--R play can collect F2 exactly once. \\[5pt]
\end{longtable}\endgroup

\twocolumn
\section{A Worked Example of Evidence-Grounded Verification}
\label{app:judge_examples}

\begin{figure*}[p]
\centering
\includegraphics[width=\textwidth]{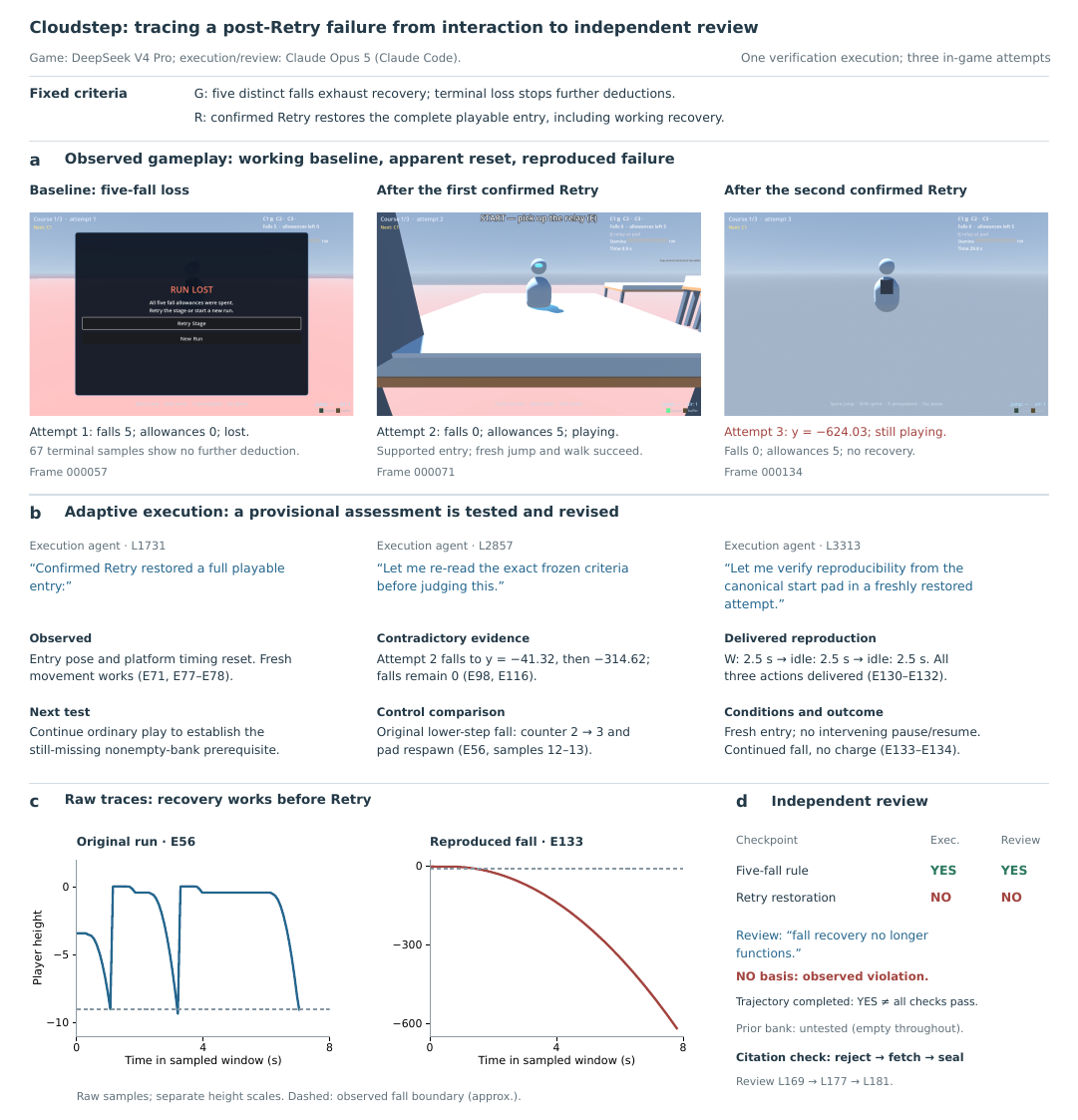}
\caption{\textbf{End-to-end trace of a post-\texttt{Retry} failure in \textit{Cloudstep}.} Across three in-game attempts within one verification execution: \textbf{(a)} keyframes and recorded states show the working five-fall rule in Attempt~1, apparent entry restoration in Attempt~2, and reproduced loss of fall recovery in Attempt~3; \textbf{(b)} execution-agent updates trace the progression from provisional entry assessment to criteria re-inspection and controlled reproduction; \textbf{(c)} raw height trajectories from events 000056 and 000133 (plotted on separate vertical scales, with dashed lines marking the observed fall boundary) contrast normal respawns against continuous post-\texttt{Retry} descent; and \textbf{(d)} independent review outputs separate trajectory completion from checkpoint correctness, flag the untested bank clause, and enforce citation grounding. \texttt{E} denotes an event ID and \texttt{L} denotes a JSONL transcript line; full criteria appear in Table~\ref{tab:cloudstep_criteria}.}
\label{fig:cloudstep_judge_process}
\end{figure*}

To illustrate how UniGameBench links task requirements to timestamped gameplay evidence and independent adjudication, we trace a complete verification run on \textit{Cloudstep} (generated by DeepSeek V4 Pro with Claude Code). Both the execution subagent and the matched review subagent run on Claude Code with Claude Opus 5; the reviewer adjudicates solely from recorded artifacts without re-executing the game. Figure~\ref{fig:cloudstep_judge_process} summarizes the end-to-end workflow, and Tables~\ref{tab:cloudstep_execution_transcript} and~\ref{tab:cloudstep_review_transcript} present key excerpts from the execution and review transcripts. All recorded observations originate from a single verification run containing three successive \emph{in-game attempts} triggered via the game's public \texttt{Retry} interface.

\subsection{Reading the Evidence Chain}
\label{app:cloudstep_evidence_chain}

Each verification run archives its frozen trajectory contract, execution skill, assistant-and-tool transcript, structured event journal, screenshots, and input receipts. Before adjudication, the independent reviewer binds the permitted evidence artifacts to the source run using their recorded SHA-256 digests, ensuring that evaluation operates against the exact contract and game build executed at collection time.

To prevent conflating intended actions with verified game behavior, the journal separates four evidentiary layers: tool requests (agent intent), delivery receipts (transport dispatch), runtime telemetry and screenshots (observed game state), and checkpoint judgments (requirement-level adjudication). Table~\ref{tab:cloudstep_state_timeline} summarizes the key state transitions and \texttt{Retry} boundaries across the run.

\begin{table*}[t]
\centering
\caption{Chronological state progression within the \textit{Cloudstep} verification execution. ``Attempt'' denotes the game's public \texttt{Retry} counter, and player height $y$ is measured in game-world coordinates.}
\label{tab:cloudstep_state_timeline}
\small
\setlength{\tabcolsep}{4pt}
\renewcommand{\arraystretch}{1.18}
\begin{tabularx}{\textwidth}{@{}>{\raggedright\arraybackslash}p{.14\textwidth}>{\raggedright\arraybackslash}p{.10\textwidth}>{\raggedright\arraybackslash}p{.34\textwidth}>{\raggedright\arraybackslash}X@{}}
\toprule
\textbf{Evidence} & \textbf{Attempt} & \textbf{Recorded state} & \textbf{Diagnostic significance} \\
\midrule
000005 & 1 & Playing; falls 0; allowances 5; active time 0.083\,s. & Initial course baseline prior to any fall allowance consumption. \\
000057, 000062 & 1 & Lost; falls 5; allowances 0; active time 225.45\,s. & Fifth-fall loss followed by 67 stable terminal samples with no further deductions. \\
000070--000071 & 2 & Confirmed Retry; playing; falls 0; allowances 5; $y=-0.4$. & Public \texttt{Retry} confirmation restores the visible entry state and fall allowances. \\
000098 & 2 & Sampled descent to $y=-41.32$; falls 0; endpoint paused. & First observed failure to register a fall upon descent; trace concludes in a paused state. \\
000116 & 2 & Resumed descent to $y=-314.62$; falls 0; allowances 5; endpoint paused. & Fall recovery remains absent after resuming, motivating an uninterrupted active retest. \\
000128 & 3 & Playing; falls 0; allowances 5; $y=-0.4$; active time 0.617\,s. & Second public \texttt{Retry} establishes a clean active entry for controlled reproduction. \\
000133 & 3 & 165 samples; active time 21.867--29.667\,s; $y:-0.4\rightarrow-618.28$; falls 0; allowances 5; playing throughout. & Delivered movement and idle windows confirm continuous active descent without fall accounting or respawn. \\
000134 & 3 & Playing; active time 29.700\,s; $y=-624.03$; falls 0; allowances 5. & Subsequent observation corroborates the persistent post-\texttt{Retry} recovery defect. \\
\bottomrule
\end{tabularx}
\end{table*}

\subsection{Fixed Requirements and the Execution Skill}
\label{app:cloudstep_contract}

The frozen \texttt{five-falls-retry} trajectory defines three sequential stages: (1) record the initial fall allowance and platform-entry state; (2) execute five distinct falls, verifying respawn after the first four and terminal loss after the fifth; and (3) confirm terminal stability before activating \texttt{Retry} and testing the restored course. Two checkpoints evaluate the five-fall rule and \texttt{Retry} restoration independently against the fixed \textsc{yes}/\textsc{no} criteria in Table~\ref{tab:cloudstep_criteria}, which remain invariant throughout execution and review.

\begin{table*}[t]
\centering
\caption{Frozen checkpoint criteria reproduced from the \textit{Cloudstep} execution contract. Both checkpoints rely on native input receipts and continuous gameplay observations, corroborated by read-only game state.}
\label{tab:cloudstep_criteria}
\small
\setlength{\tabcolsep}{4pt}
\renewcommand{\arraystretch}{1.15}
\begin{tabularx}{\textwidth}{@{}>{\raggedright\arraybackslash}p{.16\textwidth}>{\raggedright\arraybackslash}X>{\raggedright\arraybackslash}X@{}}
\toprule
\textbf{Checkpoint} & \textbf{YES criterion} & \textbf{NO criterion} \\
\midrule
Five distinct falls exhaust recovery once & Five recorded distinct falls reach stable loss with no additional idle/input deductions. & Actual allowance accounting or the loss transition contradicts the five distinct player falls, terminal frames continue charging the same fall, or a sixth playable respawn occurs. A stale explanatory ordinal alone is a presentation defect, not proof of incorrect allowance accounting or loss timing. \\
Retry restores platform phases and safe entry & Cancelling preserves the immediate attempt and stays paused until explicit Resume; confirmed Retry restores the complete playable course entry at matched active time, preserves prior bank and isolates discarded callbacks. & Cancellation changes or automatically resumes the paused attempt, or confirmed Retry fails to restore complete playable entry, loses prior bank, embeds the actor or permits discarded callbacks to corrupt restored state. \\
\bottomrule
\end{tabularx}
\end{table*}

\subsection{Execution, Intermediate Assessment, and Additional Testing}
\label{app:cloudstep_execution}

\textbf{Establishing a valid baseline.}
The execution subagent first records the initial state (0 falls, 5 allowances) and triggers five separate falls using standard movement controls. Event 000056 captures the third, fourth, and fifth falls, documenting two valid respawns followed by the transition to terminal loss. A subsequent 67-sample terminal window (event 000062) confirms that falls remain at 5, allowances at 0, and elapsed time frozen despite continued movement and idle inputs, establishing \textsc{yes} for the five-fall checkpoint.

\textbf{Checking apparent restoration.}
Native UI clicks open the post-loss dialog and confirm \texttt{Retry} (events 000066 and 000070). Event 000071 records Attempt~2 with 0 falls, 5 allowances, full stamina, a supported spawn pose, and platform phases aligned with the reset active clock, followed by a successful jump and walk (events 000077--000078). Because the subagent immediately schedules further verification of fresh inputs and banked progress, its initial note on entry restoration is logged in the transcript as a provisional working assessment rather than a final decision.

\textbf{Investigating the contradictory observation.}
While exploring from the lower practice step to populate banked progress, the player descends to $y=-41.32$ without triggering a fall deduction (event 000098). Because that capture window ends in a paused state and a resumed check reaches $y=-314.62$ with allowances still at 5 (event 000116), the subagent re-reads the frozen criteria and compares the baseline trace: in Attempt~1 (event 000056, samples 12--13), an identical descent from the practice step properly incremented the fall counter and respawned the player, even after a pause/cancel/resume cycle. This contrast prompts a dedicated reproduction run without intervening pause/resume transitions.

\textbf{Reproducing the violation.}
Triggering a second public \texttt{Retry} initializes Attempt~3 at a fresh supported entry (event 000128). The subagent dispatches a 2.5\,s \texttt{W} movement input followed by two 2.5\,s idle windows, all confirmed delivered by action receipts (events 000130--000132; see Figure~\ref{fig:cloudstep_tool_calls}). Across event 000133, the player crosses the fall boundary and descends continuously from $y=-0.4$ to $y=-618.28$ while falls remain 0, allowances remain 5, and game status remains \texttt{playing}, reaching $y=-624.03$ in event 000134. Having reproduced the failure strictly through public controls, the execution subagent records \textsc{no} for \texttt{Retry} restoration with \texttt{failure\_basis=observed\_violation}.

\textbf{Separating requested holds from observed time.}
Attempt~3 is initialized at active time 0.617\,s, and the reproduction trace begins at 21.867\,s (using each window's initial sample as its relative-time origin in Figure~\ref{fig:cloudstep_judge_process}(c)). While the three requested action windows total 7.5\,s, the retained telemetry spans 7.800\,s, and the subsequent endpoint screenshot (event 000134, $y=-624.03$) is captured immediately after the final telemetry sample (event 000133, $y=-618.28$). Preserving distinct transport receipts, telemetry spans, and screenshot timestamps keeps successive observations accurately aligned along the timeline.

\begin{table*}[p]
\centering
\caption{Selected execution-agent updates and observed evidence in the \textit{Cloudstep} run. Quoted text is taken verbatim from assistant messages; \texttt{E:L} denotes the corresponding line in the execution JSONL log.}
\label{tab:cloudstep_execution_transcript}
\small
\setlength{\tabcolsep}{4pt}
\renewcommand{\arraystretch}{1.16}
\begin{tabularx}{\textwidth}{@{}>{\raggedright\arraybackslash}p{.15\textwidth}>{\raggedright\arraybackslash}p{.12\textwidth}>{\raggedright\arraybackslash}X>{\raggedright\arraybackslash}p{.12\textwidth}@{}}
\toprule
\textbf{Stage} & \textbf{Record} & \textbf{Reply excerpt and observed action} & \textbf{Evidence} \\
\midrule
Baseline established & E:L1521 & ``Terminal stability is now fully witnessed:'' The recorded update reports 67 samples with falls 5, allowances 0, status lost, and frozen elapsed time. & 000056--000063 \\
Post-loss Retry & E:L1550 & ``Now Phase 3 --- activating Retry Stage on the stable RUN LOST panel.'' The public confirmation is opened and confirmed; the native click is recorded as delivered. & 000066--000071 \\
Provisional entry assessment & E:L1731 & ``Confirmed Retry restored a full playable entry:'' This provisional note is followed in the same reply by ``Now the fresh-input / callback-isolation test.'' & 000071, 000077--000078 \\
Further prerequisite sought & E:L2005 & ``Now I'll try to populate the missing non-vacuous prerequisite (a non-empty \texttt{campaign.banked}).'' Ordinary play to populate banked progress exposes the fall anomaly. & 000078--000098 \\
Unexpected observation & E:L2672 & ``Unexpected: walking \texttt{W} off the lower practice step produced a continuous descent past y -9 (the plane where every earlier fall latched) down to y -41.32 with falls still 0.'' & 000098 \\
Criteria checked again & E:L2857 & ``Let me re-read the exact frozen criteria before judging this.'' The agent anchors its evaluation to the original frozen contract. & 000116; frozen contract \\
Baseline compared & E:L3313 & ``Control confirmed from the frozen record.'' The reply cites event 000056 samples 12--13, where the earlier fall charged an allowance and respawned the player. & 000056, 000098 \\
Reproduction requested & E:L3313, L3379 & ``Let me verify reproducibility from the canonical start pad in a freshly restored attempt.'' A second public Retry initializes Attempt~3 for an uninterrupted active fall test. & 000128--000134 \\
Reproduction observed & E:L3406 & ``Reproduced decisively.'' The reply reports continued descent to player height $-624.03$ with zero falls, five allowances, and active play. & 000133--000134 \\
Structured decision & E:L3407, L3412 & The agent records \texttt{answer=no, failure\_basis=observed\_violation} for retry restoration and submits the five-fall checkpoint as \textsc{yes}, noting the empty-bank coverage limit. & Final execution submission \\
\bottomrule
\end{tabularx}
\end{table*}

\begin{figure*}[t]
\centering
\begin{minipage}[t]{.48\textwidth}
\textbf{Execution call (E:L3380)}\par\smallskip
\footnotesize
\begin{verbatim}
mcp__game__act_sequence
{
  "max_duration_ms": 8000,
  "capture_each_step": false,
  "actions": [
    {"keys": ["w"], "ms": 2500},
    {"keys": [], "ms": 2500},
    {"keys": [], "ms": 2500}
  ]
}
\end{verbatim}
\end{minipage}\hfill
\begin{minipage}[t]{.48\textwidth}
\textbf{Review call (R:L138)}\par\smallskip
\footnotesize
\begin{verbatim}
mcp__evidence__read_evidence
{
  "event": "event-000133.json",
  "record_path": ["capture", "samples"],
  "offset": 46,
  "limit": 14
}
\end{verbatim}
\end{minipage}
\caption{\textbf{Selected tool-call parameters recorded during execution and review.} Left: the execution subagent dispatches a bounded movement-and-idle sequence, whose delivery is confirmed separately by action events 000130--000132. Right: the review subagent retrieves a specific paginated slice of the resulting telemetry trace.}
\label{fig:cloudstep_tool_calls}
\end{figure*}

\subsection{Independent Review and Evidence-Access Validation}
\label{app:cloudstep_review}

The full execution transcript is retained for audit but is not exposed to the review agent. Review tools provide the frozen contract, action records, raw observations, and retained media, excluding the execution agent’s provisional assessments, explanations, and final judgments. For the Cloudstep run, the independent reviewer inspects the frozen contract and retrieves the recorded initial state, fall telemetry, terminal-loss frames, restored entry state, and post-Retry descent traces (Table~\ref{tab:cloudstep_review_transcript}).

This review trace illustrates how the citation validator handles references to evidence records not yet retrieved by the reviewer. The validator blocks the initial submission because it cites seven such event IDs. The reviewer subsequently retrieves six records and removes the remaining unretrieved reference before resubmitting. The accepted, sealed report satisfies the citation-delivery requirement: every cited record has been returned through the evidence tools.

Consistent with the observed evidence, the sealed review assigns \textsc{yes} to the five-fall checkpoint and \textsc{no} to \texttt{Retry} restoration, noting the functional visible reset and fresh movement alongside the reproduced loss of fall recovery and the untested preservation of non-empty banked progress. Trajectory completion is recorded independently as \textsc{yes}, reflecting full execution of the multi-stage test protocol even though one assessed game behavior failed.

\begin{table*}[t]
\centering
\caption{Independent review workflow and citation-grounding enforcement on the \textit{Cloudstep} evidence. \texttt{R:L} denotes the corresponding line in the review JSONL log.}
\label{tab:cloudstep_review_transcript}
\small
\setlength{\tabcolsep}{4pt}
\renewcommand{\arraystretch}{1.16}
\begin{tabularx}{\textwidth}{@{}>{\raggedright\arraybackslash}p{.18\textwidth}>{\raggedright\arraybackslash}p{.13\textwidth}>{\raggedright\arraybackslash}X@{}}
\toprule
\textbf{Stage} & \textbf{Record} & \textbf{Recorded response or outcome} \\
\midrule
Evidence inspection & R:L2--L138 & ``I'll start by reading the decisive evidence for both checkpoints.'' Evidence-tool calls retrieve the initial state, terminal loss, restored entry, jump trace, and paginated post-\texttt{Retry} descent telemetry. \\
First submission blocked & R:L168--L169 & The validator returns \texttt{ValueError: Final review cites evidence not delivered by review tools} for seven unretrieved event references, blocking the ungrounded report. \\
Missing evidence fetched & R:L177 & \texttt{read\_evidence\_batch} retrieves events 000001, 000007, 000058, 000066, 000070, and 000078; event 000014 is dropped so that all remaining citations are backed by delivered records. \\
Accepted final submission & R:L180--L181 & The tool returns \texttt{submitted=true}, assigning \textsc{yes} to the five-fall checkpoint and \textsc{no} to retry restoration with \texttt{failure\_basis=observed\_violation}. \\
Explicit evidential limit & Final review reason & Records that ``Prior-bank preservation stays untested'' while grounding the \textsc{no} judgment in the reproduced fall-recovery defect; trajectory completion is marked \textsc{yes} separately. \\
\bottomrule
\end{tabularx}
\end{table*}

\subsection{From Partial Success to a Checkpoint Decision}
\label{app:cloudstep_decision}

In \textit{Cloudstep}, the \texttt{Retry} checkpoint evaluates a conjunction of required behaviors rather than a majority vote over isolated features. While cancellation, entry-state restoration, and post-reset movement function properly, post-reset fall recovery fails. Table~\ref{tab:cloudstep_clause_coverage} decomposes the recorded evidence across the principal clauses relevant to this decision: positive clauses are retained as diagnostic context, observed violations establish a checkpoint failure (\textsc{no}), and untested conditions are explicitly marked as coverage limits.

\begin{table*}[t]
\centering
\caption{Clause-level evidence breakdown for the \texttt{Retry} checkpoint in \textit{Cloudstep}. A verified violation of any mandatory clause yields a checkpoint judgment of \textsc{no}.}
\label{tab:cloudstep_clause_coverage}
\small
\setlength{\tabcolsep}{4pt}
\renewcommand{\arraystretch}{1.18}
\begin{tabularx}{\textwidth}{@{}>{\raggedright\arraybackslash}p{.21\textwidth}>{\raggedright\arraybackslash}p{.18\textwidth}>{\raggedright\arraybackslash}X@{}}
\toprule
\textbf{Required behavior} & \textbf{Evidence status} & \textbf{Observed basis and analytical scope} \\
\midrule
Cancellation preserves the paused attempt & Demonstrated in run & Events 000017 and 000020 preserve the attempt ID, fall accounting, and elapsed time across an idle interval; only explicit \texttt{Resume} advances gameplay (000026). \\
Confirmed Retry restores the entry state & Supported by state & Event 000071 confirms the reset fall allowance, supported spawn pose, and platform timing aligned with the new active run clock. \\
Fresh movement is usable & Demonstrated locally & Event 000077 records a complete jump arc from $-0.4$ to $1.75$ and back to $-0.4$, followed by horizontal walking (000078). \\
The restored course retains fall recovery & Observed violation & The initial run charges a fall and respawns the player (000056), whereas post-Retry attempts 2 and 3 continue falling below the course without fall accounting or respawn (000098, 000116, 000133--000134). \\
Previously banked progress survives Retry & Not established & Because the progress bank remained empty before and after \texttt{Retry}, preservation of non-empty banked state is recorded as untested in the review. \\
\bottomrule
\end{tabularx}
\end{table*}

This decomposition cleanly separates outcomes across evaluation levels within the same episode. The pre-\texttt{Retry} five-fall checkpoint remains \textsc{yes} because its full allowance-consumption sequence was demonstrated prior to reset, whereas the post-\texttt{Retry} checkpoint is judged \textsc{no} due to the broken fall-recovery clause. Independently, the trajectory-completion status is \textsc{yes}, reflecting that the execution agent successfully carried out the full multi-stage test sequence. Similarly, the citation-grounding check rejected the initial review because it cited event records not yet delivered by the evidence tools. The reviewer retrieved six records and removed the remaining unretrieved reference before submitting the accepted verdict.

\textbf{Confirming a true functional violation.}
The final reproduction establishes all conditions required to attribute the failure to a genuine game-logic defect rather than an execution anomaly: valid movement inputs were delivered, the player departed from platform support, and unobstructed descent continued while game time advanced in an active gameplay state. Although earlier attempts terminated in a paused state, the subsequent active retest removes any ambiguity regarding runtime state.

\paragraph{Diagnostic takeaway.}
This case illustrates how multi-stage trajectory verification uncovers lifecycle-dependent state-restoration defects that launch checks, post-reset screenshots, or isolated movement probes would miss. By preserving clause-level evidence across sequential phases under fixed criteria, UniGameBench isolates the exact behavioral regression after \texttt{Retry} while retaining valid diagnostic credit for mechanics that functioned prior to reset.